\documentclass[11pt,letterpaper]{article}
\usepackage[T1]{fontenc}
\usepackage{lmodern,microtype}
\usepackage[letterpaper,margin=1in]{geometry}
\input{glyphtounicode}
\usepackage{amsmath,amssymb,amsthm,booktabs,array,graphicx,tikz}
\usepackage[colorlinks=true]{hyperref}
\definecolor{paperteal}{HTML}{155660}
\hypersetup{linkcolor=paperteal,citecolor=paperteal,urlcolor=paperteal,pdfauthor={Vasilii Korolkov},pdftitle={Can Contrast Modulation Reverse the Estimated Direction of Rightward Motion at Two Speeds? Correlation Detectors and the FlyVis Optic Flow Model}}
\newtheorem{theorem}{Theorem}
\title{\bfseries Can Contrast Modulation Reverse the Estimated\\Direction of Rightward Motion at Two Speeds?\\[3pt]\large Correlation Detectors and the FlyVis Optic Flow Model}
\author{Vasilii Korolkov\\[1pt]\small CEO at Binat, Inc.\\
\small\href{https://www.binat.us}{www.binat.us}\enspace $\cdot$\enspace\href{mailto:vk@binat.us}{vk@binat.us}\\
\small ORCID: \href{https://orcid.org/0009-0003-3605-0392}{0009-0003-3605-0392}}
\date{December 16, 2026}
\newcommand{\FullSlopeLow}{0.77}
\newcommand{\FullSlopeHigh}{1.21}
\newcommand{\StrongSlopeCount}{24}
\newcommand{\SmoothCount}{18}
\newcommand{\SmoothBaselineError}{0.028}
\newcommand{\SmoothSpectralError}{0.090}
\newcommand{\ComponentResidualPeak}{\ensuremath{-0.44}}
\newcommand{\FastControlPercent}{6.2}
\newcommand{\FastEightPercent}{\ensuremath{-19.2}}
\newcommand{\FastThreePercent}{\ensuremath{-17.9}}

\newcommand{\PhaseMovieCount}{60}
\newcommand{\PhaseFramePairs}{24,448}
\newcommand{\PhaseAngleError}{4.59\times 10^{-7}}

\begin{document}
\maketitle
\begin{abstract}
A grating can drift steadily to the right while changes in contrast reverse a motion detector's estimate. If a different contrast waveform can reverse the estimate at each of two speeds, can one waveform reverse both? For a two-delay correlation detector we construct two such speeds and prove that every shared periodic gain with the specified positive floor and fixed mean leaves at least one normalized response at or above \(72/121\). This bound is attained. For a first-order temporal filter, individual reversals coexist with exclusion of a shared reversal throughout the retention interval \(0.859\)--\(0.861\) per frame. At retention \(0.95\) an explicit waveform reverses both. We then measured an internal horizontal motion signal in one connectome-constrained FlyVis network trained to estimate optic flow. At its configured 20-ms update, all \SmoothCount{} in-band sinusoidal modulations preserved direction at both starting phases. For the phase-mean responses, carrying forward the control amplitude gave a mean absolute error of \SmoothBaselineError{} tuning peaks, compared with \SmoothSpectralError{} for a quadratic rule based on the stimulus spectrum. In a separate apparent-motion test, an 80-ms gray interval reversed the population response at the configured update. At 2.5~ms the response was positive at both tested wavelengths. All measurements use checkpoint 000. The other 49 released networks were not measured. The benchmark provides the stimulus pixels, signed responses and exact certificate checks for reproducing these results.

\end{abstract}

\section{Introduction}
A striped pattern translates to the right. Its bright and dark stripes keep their order, but the contrast changes from one video frame to the next. A direction estimator that gives greater weight to high-contrast frame pairs can report motion to the left. Which waveforms produce that error depends on the speed. We ask a stronger question: if a separate waveform can reverse the estimate at each of two speeds, must there be one waveform that works at both?

Let \(S_s(g)\) be the signed response to grating \(s\) under a periodic contrast gain \(g\), normalized so that constant contrast gives \(S_s=1\). A reversal means \(S_s<0\). An experimenter who can choose the gain after seeing the speed needs one witness for each grating. A common reversal requires a single gain with \(\max\{S_A(g),S_B(g)\}<0\). In both experiments the gain stays positive, is bounded above, and has the same temporal mean. This fixes the physical motion and excludes a contrast-polarity exchange. It still leaves infinitely many admissible gains and periods.

A three-frame pulse train illustrates the distinction between drift and image evidence. On the faster grating, the phase advances by almost a full cycle between successive high-contrast frames. Its displacement modulo one wavelength is \(3\arccos(-1/3)-2\pi\simeq-31.6^\circ\). At 50 frames per second the pulse train places a component at about \(-1.46\)~Hz alongside the forward carrier. An adjacent-frame phase estimate follows the carrier; a detector integrating frame pairs over several delays can favor the backward component. This distinction matters for motion estimation under changing illumination, including the interpretation of direction-selective features in a network trained on optic flow.

We give exact individual witnesses and a sharp common lower bound for a two-delay detector (Theorem~\ref{thy:delay-bound}). We then show that the separation persists across an interval of first-order filter retentions (Proposition~\ref{prop:separation-band}) and give a shared reversal at a longer retention (Theorem~\ref{thy:lowpass-bound}). Finally, we apply the stimuli and matched controls to the horizontal T4/T5 population of one released FlyVis network. This experiment tests both direction and amplitude: a model can get the sign right on every grating while predicting the effect of changing contrast poorly.

\section{Related work in motion estimation and fly vision}
\label{sec:related}

In differential optical flow, the brightness-constancy equation links the change in a pixel to the local image gradient and velocity \cite{horn}. Our manipulation changes contrast along a translating stripe. Its spatial phase still specifies horizontal displacement, so the known motion provides an independent reference. Motion-energy models instead combine the squared outputs of space--time filters tuned to different directions \cite{adelson}. Contrast modulation redistributes power among those filters even when the phase of the moving carrier advances uniformly.

Fleet and Jepson estimated component velocity from changes in local phase after spatiotemporal filtering \cite{fleet}. For the gratings here, the phase of one known Fourier component supplies a direct check of physical direction. Tests of optical flow networks have shown that a local adversarial patch can disturb flow far outside the patch \cite{ranjan} and that the effect of a perturbation depends on network architecture and whether it is tailored to an image pair \cite{schrodi}. You and colleagues varied infrared illumination between frames to disrupt brightness constancy \cite{you}. These studies quantify errors in the estimated flow field. We ask whether a single spatially uniform contrast waveform can reverse a signed motion estimate at two speeds.

Correlation detectors derive a direction signal by comparing contrast at neighboring locations at different times. Hassenstein and Reichardt used displaced stimuli to study how spatial order, temporal order and contrast sign determine insect motion responses \cite{hr}. Van Santen and Sperling describe temporal aliasing in terms of the phase response of a linear temporal filter. For a drifting sinusoid the directional response depends on the sine of the phase lag, which changes sign as the lag crosses \(\pi\). They note that the first-order low-pass filter proposed by Reichardt as a special case avoids this error because its phase lag stays below \(\pi/2\) at positive frequencies \cite{vansanten}. Our gain multiplies that sinusoid and introduces temporal sidebands. A first-order filter can weight these components differently, so the single-sinusoid result is consistent with the reversals studied here.

Watson, Ahumada and Farrell described how sampling a moving image creates spectral replicas and how the human observer's range of visible spatial and temporal frequencies determines when these replicas become detectable \cite{watson}. Poggio and Reichardt showed how a correlation model represents the time-averaged response of a symmetric two-input motion detector with nonlinearities through second order \cite{poggio}. Together these analyses explain why a temporal modulation can add a backward-moving component and why its power can contribute to a signed detector response. Here the modulation retains a positive contrast floor and a fixed mean. We ask whether its spectral power can be distributed so as to reverse two carriers \emph{simultaneously}, and bound what any periodic waveform satisfying those restrictions can achieve in the specified detectors.

The sign of the \emph{input} contrast matters. In classical reverse-phi, light and dark exchange places as the image moves. Tuthill, Chiappe and Reiser measured reverse-phi responses in fly steering and in dendritic calcium signals. At high contrast-flicker rates they found departures from a simple elementary motion detector and proposed temporal aliasing in a delay line as one possible explanation \cite{tuthill}.

Inserting a uniform field between displaced images can also reverse apparent motion. Shioiri and Cavanagh reported this effect in 1990 for random-dot patterns separated by a gray interval \cite{shioiri}. In the motion-energy model of Strout and colleagues, a biphasic temporal response lets the negative lobe of the response to the first image interact with the second image, reversing the direction signal at certain intervals \cite{strout}. Sheliga and colleagues observed reversed initial ocular following in humans using a single quarter-cycle displacement of a sinusoidal grating across a gray interval \cite{sheliga}. Our apparent-motion control repeats this spatial step. Wu, Gou and Clark reported a reversal of fly turning for gratings interleaved with uniform frames and found evidence for an afterimage upstream of T4/T5 \cite{wu}. In our continuous-drift tests, positive gain preserves the polarity of the moving carrier at every frame and keeps its contrast above zero. Its temporal autocorrelations can change even under these restrictions.

A connectome-constrained network provides a way to measure how the same movies change a direction-selective population response. Lappalainen and colleagues trained recurrent fly visual-system models to estimate optic flow and compared their predicted neuronal responses with physiological measurements, including the preferred directions of T4 and T5 subtypes \cite{flyvis}. Dhawan tested three-level reverse-phi on 50 FlyVis networks, reported the main adversarial reversal margins for ten of them and evaluated attack transfer across all 50. The reverse-phi outcome depended on stimulus period and velocity, and task-matched convolutional networks also exhibited it \cite{dhawan}. Garcia-Duran and colleagues linked failures on adversarial textures and reverse-phi stimuli to a common motion statistic in FlyNet on a collision-detection task \cite{garcia}. Watanabe found directionally structured decoded flow for static patterns in FlyVis. Those signals depended on stimulus phase and the network--decoder pairing, and were approximately three orders of magnitude smaller than the response to real rotation \cite{watanabe}.

We use the same gain constraints for the analytic detectors and the network. In FlyVis the finite stimulus panel lets us compare the signed readout at both carrier frequencies for each contrast waveform.

\section{Contrast modulation in a correlation detector}\label{thy:setup}

Consider a grating on a ring of 80 pixels. At pixel \(x\) and integer frame \(t\) the luminance is
\begin{equation}
 I_{s,t}(x)=\tfrac12+Cg_t\cos(kx-\omega_s t+\phi_s),\qquad
 C=\tfrac38,\quad k=\tfrac{\pi}{8},\quad
 (\cos\omega_A,\cos\omega_B)=(\tfrac23,-\tfrac13).
 \label{thy:movie}
\end{equation}
We take \(0<\omega_s<\pi\). Both carriers move rightward, by \(2.142\) and \(4.865\) pixels per frame respectively. The ring contains five whole wavelengths. The spatial average therefore eliminates dependence on the initial phase \(\phi_s\). Our main class consists of real, spatially uniform gains of any finite integer period \(P\), with
\begin{equation}
  b=\tfrac18\le g_t\le1,\qquad
  \langle g\rangle=\mu=\tfrac{11}{32},\qquad
  r_\ell=\langle g_t g_{t-\ell}\rangle .
  \label{thy:gain}
\end{equation}
Angle brackets denote a complete-period average. Only the gain wraps after \(P\) frames. The grating continues to advance. Every gain in this class preserves contrast polarity and spatial mean luminance.

Let \(w_\ell\) be the weights on causal delays \(\ell\ge1\), with \(\sum_\ell |w_\ell|<\infty\). For each delay we average
\(I_{s,t-\ell}(x)I_{s,t}(x+1)-I_{s,t-\ell}(x+1)I_{s,t}(x)\)
over pixels and time. The difference of the two cosine products gives \(C^2\sin k\,r_\ell\sin(\ell\omega_s)\). Define \(S_s\) by dividing the weighted sum by its value at the constant gain \(\mu\), provided that control is positive. Then
\begin{equation}
  S_s(g)=
  \frac{\sum_{\ell\ge1} w_\ell r_\ell\sin(\ell\omega_s)}
       {\mu^2\sum_{\ell\ge1} w_\ell\sin(\ell\omega_s)} .
  \label{thy:score}
\end{equation}
For a fixed detector and speed, \(S_s<0\) is a reversal. A single gain reverses both scenes exactly when \(\max(S_A,S_B)<0\).

Equation~\eqref{thy:score} explains how a positive modulation can change the sign. The carrier advances by less than half a wavelength per frame, yet a comparison several frames apart can accumulate enough phase for \(\sin(\ell\omega_s)\) to be negative. Repeating high-contrast frames at a chosen separation increases the weight of those frame pairs in the correlation. In a fixed-lag comparison this is temporal aliasing of a translating periodic pattern. A mixture of lags can switch sign when the relative contributions change. In the frequency domain, multiplying the grating by a temporal modulation produces sidebands. The signs and sensitivities of the detector at those frequencies determine the net directional response.

\subsection{Two delays with an attainable common bound}\label{thy:delays}

Take \(w_3=w_4=1\) and all other weights zero. Substituting the two temporal frequencies in \eqref{thy:score} gives
\begin{equation}
 S_A=\frac{21r_3-8r_4}{13\mu^2},\qquad
 S_B=\frac{-15r_3+28r_4}{13\mu^2}.
 \label{thy:delay-score}
\end{equation}
Thus \(A\) reverses for \(r_4/r_3>21/8\), while \(B\) reverses for \(r_4/r_3<15/28\). Each condition can be met separately. In a period of eight frames, set two gains to one and the other six to \(b\). If the high frames have indices \(0,4\), the fourth-lag overlap is maximal. If they have indices \(0,3\), the third-lag overlap grows while the fourth-lag overlap vanishes.\footnote{Overlap here counts products of the deviations from the floor \(b\). All raw lag products are strictly positive.}

\begin{table}[htbp]
 \centering\small
 \caption{Complete-period normalized responses in the two-delay control. Indices start at zero. The two individual witnesses have identical gain histograms.}
 \label{thy:delay-table}
 \begin{tabular}{@{}lrrrr@{}}\toprule
 High indices & \(r_3\) & \(r_4\) & \(S_A\) & \(S_B\)\\\midrule
 Constant \(\mu\) & \(121/1024\) & \(121/1024\) & \(1\) & \(1\)\\
 \(0,4\) & \(9/128\) & \(67/256\) & \(-632/1573\) & \(6424/1573\)\\
 \(0,3\) & \(85/512\) & \(9/128\) & \(2994/1573\) & \(-534/1573\)\\
 \(0,1\) & \(9/128\) & \(9/128\) & \(72/121\) & \(72/121\)\\\bottomrule
 \end{tabular}
\end{table}

\newtheorem{motionprop}{Proposition}
\begin{theorem}[Two-delay minimax]\label{thy:delay-bound}
Let \(0\le b\le\mu\le1\), \(\mu>0\), and allow every finite-period gain in \([b,1]\) with mean \(\mu\). Suppose the two positive-control-normalized scores are
\(S_s=[p_s r_3+(1-p_s)r_4]/\mu^2\).
If the interval with endpoints \(p_A,p_B\) intersects \([0,1]\), every common gain satisfies
\[
 \max(S_A,S_B)\ge \frac{L}{\mu^2}
    =1-(1-b/\mu)^2,\qquad L=2b\mu-b^2 .
\]
If additionally \(\mu\le(3+4b)/7\), this bound is attained.
\end{theorem}
\begin{proof}
For every lag, \(r_\ell=L+\langle(g_t-b)(g_{t-\ell}-b)\rangle\ge L\). Choose a convex combination of the two scores whose coefficient on \(r_3\) is \(q\in[0,1]\) before division by \(\mu^2\). Its other coefficient is \(1-q\), which proves the inequality. For attainment use a seven-frame cycle \((h,h,h,b,b,b,b)\), where \(h=(7\mu-4b)/3\). The hypotheses give \(b\le h\le1\). Two of the first three positions never differ by \(3\) or \(4\) modulo seven. Thus both lag products equal \(L\) and both scores attain the lower bound. The mean restriction is a sufficient construction. Constant zero gain has no normalized response.
\end{proof}
For equal weights on delays three and four, \(p_s=\sin(3\omega_s)/[\sin(3\omega_s)+\sin(4\omega_s)]\) when the constant response is positive. At the reference speeds these weights are \(21/13,-15/13\); mixing the scores with weights \(5/12,7/12\) eliminates \(r_3\). The sharp value \(72/121\) follows from the floor and mean, and the adjacent eight-frame peaks in Table~\ref{thy:delay-table} also attain it. Separate reversal at both speeds is a further property, not a hypothesis of the minimax identity.

The separation persists when the weight on delay four is changed to \(h>0\). Both constant controls are positive for \(15/28<h<21/8\). In that interval the sign thresholds apply to \(h r_4/r_3\). Writing \(d_A=21-8h\), \(d_B=28h-15\), the convex weights \(15d_A/(468h)\), \(21d_B/(468h)\) again leave \(r_4/\mu^2\). The common minimum therefore remains \(72/121\). Both scenes are individually reversible exactly when \(189/268<h<335/168\). Indeed \(L\le r_\ell\le U=(1+b)\mu-b=67/256\), by the squared-difference bound \(r_\ell\le\langle g^2\rangle\) and \((g-b)(1-g)\ge0\). The first individual schedule in Table~\ref{thy:delay-table} attains the maximum ratio \(U/L\). To approach the opposite extreme \(L/U\), use high indices \(0,3,\ldots,3(3N-1)\) in a period \(12N\). Then \(r_4=L\) and \(r_3=U-(1-b)^2/(12N)\). Substitution of the two extreme ratios gives the open interval above.

\subsection{A signed control at matched contrast energy}\label{thy:signed}
Changing the sign of \(g_t\) reverses contrast polarity at the affected frames. To isolate the role of the allowed period in this larger class, retain the mean \(\mu\) and bound the mean square by \(E=67/256\), the value of the eight-frame positive witnesses. Set \(V=E-\mu^2=147/1024\). With the Fourier transform normalized by \(1/P\), let \(v_j=|\widehat{g-\mu}_j|^2\) and \(\theta_j=2\pi j/P\). Then
\begin{equation}
 r_\ell=\mu^2+\sum_jv_j\cos(\ell\theta_j),\qquad
 v_j\ge0,\qquad \sum_j v_j\le V .
 \label{thy:acf}
\end{equation}

For \(P=8\), the exact minimum of \(\max(S_A,S_B)\) is
\begin{equation}
 m_8=\frac{1028-588\sqrt2}{2057}=0.095499\ldots .
 \label{thy:signed-opt}
\end{equation}
To verify the lower bound put \(a_j=(21\cos3\theta_j-8\cos4\theta_j)/13\) and \(b_j=(-15\cos3\theta_j+28\cos4\theta_j)/13\). In the convex combination \(\lambda S_A+(1-\lambda)S_B\), take \(\lambda=(411+26\sqrt2)/612\). Direct substitution for \(j=1,2,3,4\) shows that the smallest combined coefficient \(\lambda a_j+(1-\lambda)b_j\) is \(-(7+4\sqrt2)/17\), attained at \(j=1,4,7\) over the full set of nonzero modes. Equation~\eqref{thy:acf} bounds the combined score below by \(1-(V/\mu^2)(7+4\sqrt2)/17=m_8\). Equality follows by assigning fraction \(s=(5-2\sqrt2)/17\) of the variance to the alternating mode \(j=4\). Explicitly,
\[
 g_t=\mu+\sqrt{2V(1-s)}\cos(\pi t/4)+\sqrt{Vs}\,(-1)^t .
\]
Substitution gives \(S_A=S_B=m_8\), and the sum of the three absolute amplitudes is below \(0.98\). Thus the optimum is attained even under \(|g_t|\le1\). For \(P=7\), shifts by three and four have the same autocorrelation because \(4\equiv-3\bmod 7\). The gain \(\mu+\sqrt{2V}\cos(2\pi t/7)\) has the same mean and variance, lies in \([-1,1]\), and gives both scores \(1-(147/121)\cos(\pi/7)<0\). An observation of 56 frames contains whole periods for both comparisons.

\section{A first-order temporal filter}\label{thy:lowpass}

A delay distribution arises directly from an exponentially filtered input. Let \(y_t(x)=\rho y_{t-1}(x)+(1-\rho)I_t(x)\) with \(0<\rho<1\), and compare \(y_{t-1}\) at one pixel with the present input at its neighbor. The one-frame offset fixes the timing convention. In steady state the weights in \eqref{thy:score} are \(w_\ell=(1-\rho)\rho^{\ell-1}\). The unmodulated response is positive on both gratings since
\(\sum_{\ell\ge1}\rho^{\ell-1}\sin(\ell\omega)=\sin\omega/(1-2\rho\cos\omega+\rho^2)>0\).

\begin{theorem}\label{thy:lowpass-bound}
Under \eqref{thy:movie}--\eqref{thy:gain}, at retention \(\rho=43/50\) both gratings admit individual reversals. Every admissible shared gain of any finite integer period satisfies
\[
       \max(S_A,S_B)\ \ge\ \frac{49671}{3025000}>0.01642 .
\]
At retention \(\rho=19/20\), a single admissible gain reverses both gratings.
\end{theorem}

\paragraph{Individual and shared witnesses.}
At \(\rho=43/50\) the witness for \(A\) consists of ten length-six blocks with high index \(3\), followed by four length-nineteen blocks with high indices \(3,4,9,10,15,16\). Each block uses local zero-based indexing and levels \(b,1\). The witness for \(B\) repeats \((25/32,b,b)\). At \(\rho=19/20\) use a length-thirteen gain with ones at \(0,6,12\), gain \(\mu\) at \(7\), and \(b\) elsewhere. All three have the required mean.
For each schedule, set \(z=\rho e^{i\omega}\). The weighted numerator in \eqref{thy:score}, after canceling the factor \(1-\rho\), is
\[
 \frac{1}{\rho}\operatorname{Im}
 \frac{\sum_{\ell=1}^P r_\ell z^\ell}{1-z^P}.
\]
Since \(\cos\omega\) is rational, every complex operation in this expression can use pairs \(p+i q\sin\omega\) with \(p,q\) rational. Dividing by the corresponding control cancels \(\sin\omega\). This gives exact signs for the schedules in Table~\ref{thy:lp-witness} without truncating the infinite response.

\begin{table}[htbp]\centering\small
\caption{Steady-state normalized scores for the exponential filter. Values are rounded after the sign check in rational arithmetic. The first witness produces a small negative signal, about \(0.044\%\) of the constant-gain response on \(A\).}
\label{thy:lp-witness}
\begin{tabular}{@{}lrlrr@{}}\toprule
Retention & Period & Gain & \(S_A\) & \(S_B\)\\\midrule
\(0.86\) & 136 & Individual for \(A\) & \(-0.00043618\) & \(+0.48459652\)\\
\(0.86\) & 3 & Individual for \(B\) & \(+0.76478913\) & \(-3.00268181\)\\
\(0.95\) & 13 & Shared & \(-0.95943519\) & \(-1.50227194\)\\\bottomrule
\end{tabular}
\end{table}

\paragraph{Amplitude of the individual reversal.}
The period-136 response is close to zero. To test whether this magnitude is forced by the filter, consider a longer analytic witness for scene \(A\), constructed separately from the schedules in Table~\ref{thy:lp-witness}. Concatenate \(3n\) six-frame blocks with high index 1 and \(2n\) thirteen-frame blocks with high indices \(1,2,7,8\), using levels \(b,1\). Exactly \(11n\) of the \(44n\) frames are high. At \(\rho=43/50\), \(n=10\) gives \(-0.006210<S_A<-0.006209\); \(n=100\) gives \(-0.009859<S_A<-0.009858\) and \(0.90850<S_B<0.90852\). These intervals follow by evaluating the first 160 terms of \eqref{thy:score} rationally using \(\sin(\ell\omega)/\sin\omega\). The absolute omitted contribution is at most
\[
 \frac{2U(1-2\rho c+\rho^2)\rho^{160}}{\mu^2(1-\rho)},
 \qquad c=\cos\omega,\quad U=67/256,
\]
since \(r_\ell\le U\) and \(\sin\omega>1/2\) at both speeds. Longer periods thus give a larger negative mean response at the cost of longer observation times. The period-4400 witness still reaches only about one percent of the unmodulated response.

\paragraph{An all-period certificate at retention \(43/50\).}
It remains to exclude all shared gains at this retention. A numerical search over a finite set of periods cannot establish this part of Theorem~\ref{thy:lowpass-bound}. Write \(e_j=v_j/\mu^2\), \(x_j=\cos\theta_j\) and let \(T_\ell(x)\) denote the Chebyshev polynomial \(\cos(\ell\arccos x)\). Equation~\eqref{thy:acf} gives the normalized centered lag products \(M_\ell=(r_\ell-\mu^2)/\mu^2=\sum_j e_jT_\ell(x_j)\). For \(c=\cos\omega\), \(z_0=1+\rho^2\), the normalized score has representation
\begin{align}
 S_c&=1+\sum_j e_j H_c(x_j),\qquad H_c(x)=N_c(x)/D_c(x),\label{thy:transfer}\\
 N_c(x)&=(z_0-2\rho c)(z_0x-2\rho c),\nonumber\\
 D_c(x)&=(z_0-2\rho c x)^2-4\rho^2(1-c^2)(1-x^2).\nonumber
\end{align}
This follows by evaluating the sine sums at \(\omega\pm\theta_j\). The denominator is the product of the positive terms \(\lvert1-\rho e^{i(\omega\pm\arccos x)}\rvert^2\).

The spectral powers alone do not encode the gain range. To use this constraint set \(u_t=(g_t-b)/(1-b)\in[0,1]\), which has mean \(1/4\). Then \(M_\ell=(784/121)(\langle u_t u_{t-\ell}\rangle-1/16)\). We use the following valid inequalities.
\begin{enumerate}
\item \(M_0\le147/121\) since \(u_t^2\le u_t\), and \(-M_\ell\le49/121\) since all products are nonnegative.
\item For \(0<i<j\), any sum of two of \(M_i,M_j,M_{j-i}\) minus the third is at most \(147/121\). For instance \(xy+xz-yz\le x\) on \([0,1]^3\) by checking binary vertices and interpolating separately in each variable. Apply this to three shifted gains, average and permute the shifts.
\item \(W=-\sum_{\ell=1}^5(6-\ell)M_\ell\le343/121\). On six consecutive samples \(1-\sum_i u_i+\sum_{i<j}u_iu_j\ge0\), since the expression at a binary vertex with \(k\) ones is \((k-1)(k-2)/2\). Separate affine interpolation and averaging give the stated bound. These pointwise inequalities also hold when shifts coincide modulo \(P\).
\end{enumerate}

Let \(L_h(M)\le B_h\) denote these inequalities and construct \(G(x)=\sum_h\eta_h L_h(T_0(x),T_1(x),\ldots)\) with the nonnegative multipliers in Table~\ref{thy:mult}. Use \(\lambda=86717/100000\) and abbreviate the two sets of polynomials in \eqref{thy:transfer} by \(N_A,D_A,N_B,D_B\). The degree-22 polynomial
\begin{equation}
  p=\lambda N_A D_B+(1-\lambda)N_B D_A+G D_A D_B
  \label{thy:certpoly}
\end{equation}
is positive on \([-1,1]\). Here is a reproducible exact check. Expand \(p(2u-1)=\sum_i q_i u^i\). Its Bernstein coefficients on \([0,1]\) are \(b_k=\sum_{i=0}^k q_i\binom{k}{i}/\binom{22}{i}\). Subdivide three times at the midpoints by averaging adjacent Bernstein coefficients (de Casteljau subdivision). Each of the 23 coefficients on each of the eight resulting intervals exceeds \(1/1000\), as verified over rational numbers in \texttt{verify\_lowpass.py}. Positivity follows throughout each interval because Bernstein basis polynomials are nonnegative and sum to one.

\begin{table}[htbp]\centering\small
\caption{Rational certificate for Eq.~\eqref{thy:certpoly}. Each listed integer multiplier is divided by \(100000\). Signs for triples apply to \(M_i,M_j,M_{j-i}\) in that order.}
\label{thy:mult}
\begin{tabular}{@{}llr@{}}\toprule
Linear form & Lag or triple \((i,j,\mathrm{signs})\) & Multiplier numerator\\\midrule
\(M_0\) & --- & 27500\\
\(-M_\ell\) & \(2,4,8,10,16\) & \(8591,16171,2742,2962,706\)\\
Triple & \((6,7,++-)\) & 8107\\
 & \((1,13,-++)\) & 3433\\
 & \((6,11,+-+)\) & 5359\\
 & \((6,13,++-)\) & 1739\\
 & \((6,17,+-+)\) & 3577\\
 & \((6,18,+-+)\) & 2168\\
\(W\) & \(1,\ldots,5\) & 8009\\\bottomrule
\end{tabular}
\end{table}

Finally divide \eqref{thy:certpoly} by \(D_A D_B>0\), weight by the nonnegative powers \(e_j\), and sum over frequency. Since \(\sum_j e_jG(x_j)=\sum_h\eta_hL_h(M)\le\sum_h\eta_hB_h\),
\[
 \max(S_A,S_B)\ge\lambda S_A+(1-\lambda)S_B
 \ge 1-\sum_h\eta_h B_h=\frac{49671}{3025000}.
\]
Together with the three explicit witnesses this completes the proof. The bound suffices for exclusion. The strict individual reversals and the positive common margin persist in a neighborhood of \(43/50\). The witnesses have finite periods, and the kernels in \eqref{thy:transfer} vary uniformly continuously with \(\rho\) on the compact frequency interval near that retention, with \(\sum_j e_j=M_0\le147/121\). These results alone give no unique transition point. The interpretation in physical time depends on frame duration through the decay time \(-\Delta t/\log\rho\).

\subsection{Which parameter changes remove the exclusion?}\label{thy:map}
\begin{figure}[htbp]\centering
\resizebox{0.89\linewidth}{!}{\input{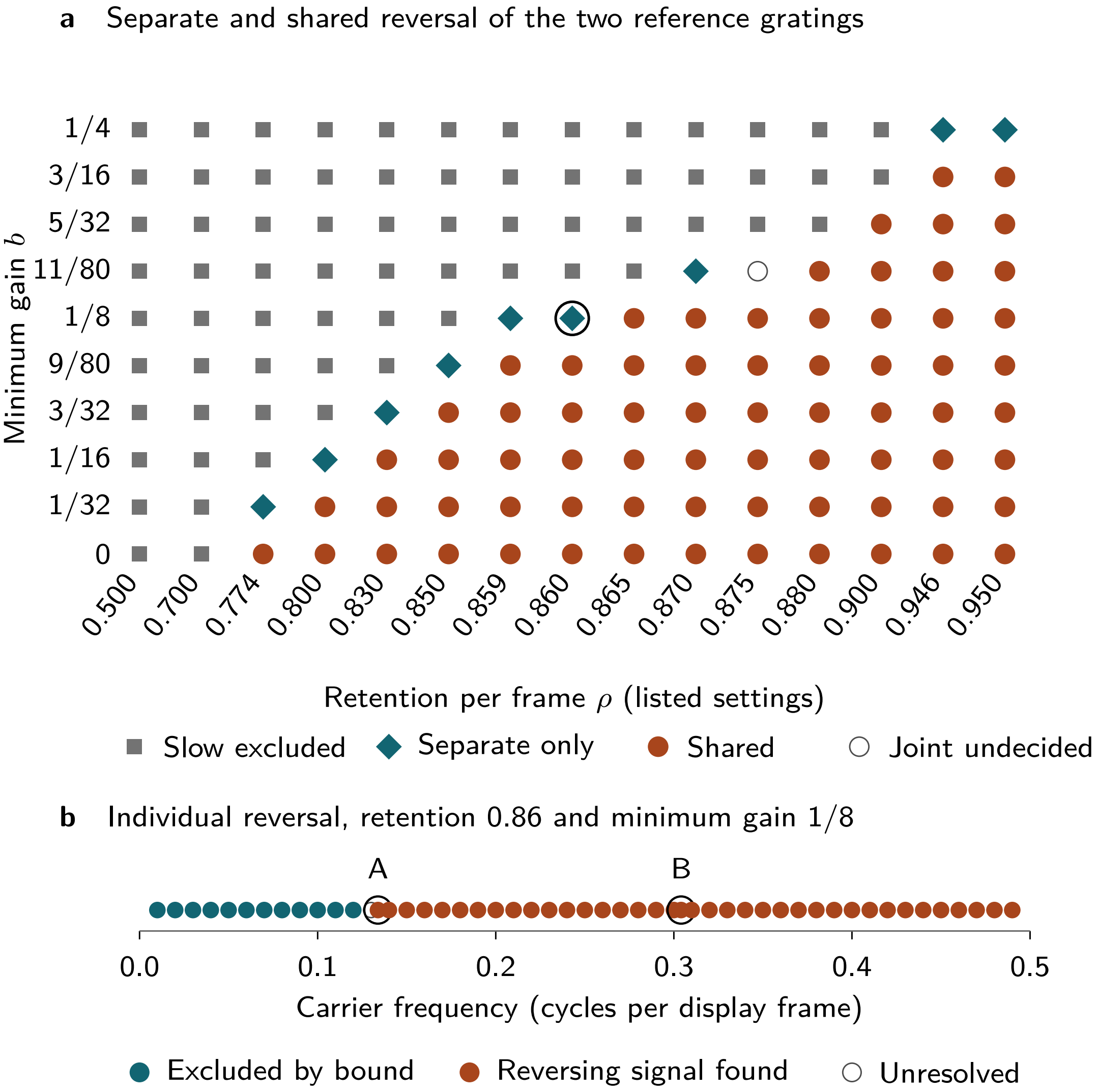}}
\caption{Which contrast schedules can reverse a grating? (a) Each column is a tested retention, equally spaced for readability. A gray square certifies that the slow grating alone cannot reverse. A teal diamond gives a reversing waveform for each grating and a certificate excluding every common waveform. A rust circle gives a common waveform. The open circle has individual witnesses for both gratings and an undecided joint status. The ring marks the reference parameters. (b) Individual reversal at sampled carrier frequencies for \(\rho=0.86\), \(b=1/8\). Rings identify the reference carriers.}
\label{fig:theory}\end{figure}

Figure~\ref{fig:theory} distinguishes exclusion of the slow grating alone from exclusion that requires both gratings. For each retention and floor we recomputed the spectral lower bound, including the moment correction when it improved the result. For general floor \(b\), the normalized variable \(u=(g-b)/(1-b)\) has mean \(d=(\mu-b)/(1-b)\). With \(s=(1-b)^2/\mu^2\), the variance and triangle caps are \(sd(1-d)\), the cap for \(-M_\ell\) is \(sd^2\), and the six-frame cap is \(s(15d^2-6d+1)\). These follow by the same pointwise inequalities as above. If the residual \(H_{\rm mix}+G\) has lower bound \(h\), its contribution is at least \(\min(0,h)M_0^{\rm cap}\). To bound a polynomial ratio on a frequency subinterval we use a common-degree Bernstein representation. When the denominator coefficients are positive, their normalized contributions make the ratio a convex combination of coefficient ratios.

The witness search ranked finite waveforms by their spectra, then checked signs directly with rational lag products. We also concatenated long runs of three six-frame blocks with high index sets \(\{0\}\), \(\{0,1\}\), and \(\{0,3\}\). Integer block counts enforce the prescribed mean. For these signals the verifier includes every junction and bounds the discarded infinite lag tail geometrically. A search result supplies an upper bound on the minimax. On the \(15\times10\) grid, 69 points rule out slow-grating reversal by itself, nine admit individual reversals while excluding a common gain, and 71 admit a common gain. At the remaining point \((\rho,b)=(0.875,11/80)\), both gratings reverse individually and the joint bounds straddle zero. All slow-grating statuses are therefore determined. Of the 68 joint exclusions obtained with the original spectral certificate, three exhibit individual reversals of both gratings and 65 also exclude the slow grating alone.

To strengthen the lower bounds, put \(u_t=(g_t-b)/(1-b)\), revisit the sequence from a uniform starting phase, and independently round each visited value to a Bernoulli bit with conditional mean \(u_t\). This preserves the products at every positive lag in expectation, including lags equal to a waveform period. A word of \(k+1\) consecutive bits and its one-sample shift have identical length-\(k\) marginals. We combine these stationarity identities with the gain variance cap and the nonnegative spectral measure of the original gain. The archived rational dual checks one inequality per binary word and one polynomial inequality on the full frequency domain. The certificate construction is given below.

For the complementary constructive bounds, concatenate long runs of pulse trains, each with a different period and duty cycle. Choose rational duration shares so that the full waveform has exactly the required mean. If there are \(J\) runs and \(P\) frames in one repeat, at most \(J\ell\) products of lag \(\ell\) cross a boundary. On the two reference carriers \(\sin\omega>1/2\); hence replacing ideal infinite runs by the finite repeat costs at most \(2J(1-2\rho\cos\omega+\rho^2)/[\mu^2P(1-\rho)^2]\) in the normalized score. The certificates include this error. Table~\ref{tab:band-spacing} quantifies the retention scale on which individual and shared witnesses appear as the floor varies.

\begin{table}[tbp]\centering\small
\caption{First reversing witnesses in a refined retention scan for each gain floor. We scan \(0.50\) to \(0.95\) in steps of \(0.005\), then refine the first successful cell in steps of \(0.0005\). The last column is the difference between two sampled witness locations. Only Proposition~\ref{prop:separation-band} certifies separation throughout a continuous interval.}\label{tab:band-spacing}
\begin{tabular}{@{}lrrr@{}}\toprule
Floor \(b\) & Slow witness & Shared witness & Difference in \(\rho\)\\\midrule
\(0\) & 0.7365 & 0.7710 & 0.0345\\
\(1/32\) & 0.7610 & 0.7875 & 0.0265\\
\(1/16\) & 0.7905 & 0.8120 & 0.0215\\
\(3/32\) & 0.8220 & 0.8375 & 0.0155\\
\(9/80\) & 0.8435 & 0.8530 & 0.0095\\
\(1/8\) & 0.8590 & 0.8645 & 0.0055\\
\(11/80\) & 0.8700 & 0.8760 & 0.0060\\
\(5/32\) & 0.8845 & 0.8930 & 0.0085\\
\(3/16\) & 0.9085 & 0.9225 & 0.0140\\
\(1/4\) & 0.9450 & \multicolumn{2}{c}{No shared witness in scan}\\\bottomrule
\end{tabular}\end{table}

\begin{motionprop}[Separation throughout a retention interval]\label{prop:separation-band}
For \(b=1/8\), \(\mu=11/32\) and the two reference carriers, each carrier admits a strictly negative normalized response throughout \(0.859\le\rho\le0.861\). For every admissible periodic gain in this interval, \(\max(S_A,S_B)\ge12921/3025000>0\).
\end{motionprop}
\noindent The verifier is \texttt{map\_certificates.py --interval}. To obtain the bound we added a cushion of \(1/100\) to the polynomial \(G\) and subtracted that cushion times the variance cap from the score bound. The cleared numerator has degrees at most eight in retention and 22 in modulation-frequency cosine. The tensor-product Bernstein coefficients are checked on the retention interval and eight frequency subintervals. For the two individual waveforms of periods 4400 and three, interval evaluation of the first 140 lags plus a geometric tail verifies negative scores throughout. At a 20-ms frame duration this certified interval corresponds to 131.59--133.64~ms. Already at \(\rho=0.865\) a finite common waveform reverses both gratings. These are inner and outer examples; they do not establish a globally unique window.

\begin{motionprop}[Maximum magnitude of a slow-grating reversal]\label{prop:slow-strength}
Under the assumptions of Proposition~\ref{prop:separation-band}, \(S_A>-0.03463\) for every admissible periodic gain and every \(\rho\) in the stated interval. Thus the magnitude of any negative slow-grating response is below \(3.5\%\) of the constant-gain response at the same retention.
\end{motionprop}
\noindent To verify the bound, use the finite-word inequality below with \(k=13\), hence \(2^{14}\) binary words. The stored rational coefficients are fixed across the entire retention interval. For the residual \(H_A-\sum_{\ell=0}^{13}y_\ell T_\ell\), the cleared numerator has degree at most 15 in \(x\) and four in \(\rho\). The denominator is strictly positive. The verifier \texttt{band\_amplitude.py} expresses both polynomials in a common tensor-product Bernstein basis on 64 frequency-cosine subintervals and the full retention interval. All denominator coefficients are positive. The smallest coefficient ratio bounds the residual below and gives \(S_A\ge -0.03462993\) after outward rounding. At \(\rho=0.86\) the period-4400 construction above attains a reversal of about \(0.99\%\). The upper bound and this attainable example quantify different sides of the optimization.

\begin{motionprop}[A bracket on the gain floor]\label{prop:floor-bracket}
For the same two carriers and mean at \(\rho=0.86\), a shared reversal exists for \(0\le b\le0.1203\); every admissible waveform fails to reverse both carriers for \(0.1219\le b\le\mu\).
\end{motionprop}
\noindent At the lower endpoint, \texttt{block\_witnesses.py} computes a finite block waveform with both scores below \(-0.00020\), including all junctions and an infinite-tail enclosure. At the upper endpoint the certificate gives \(\max(S_A,S_B)\ge336557561/2363281250000>0\). The command \texttt{certify.py --map} reproduces both calculations. Raising the floor restricts the admissible waveforms, which extends each endpoint result to the stated range. This locates the effect of the modulation-depth constraint with fixed peak, mean, speeds and memory. For comparison, the period-80 witness at \(b=3/32\) gives \((-0.04872,-0.02482)\). A single unit flash every six frames gives \((-2.361,-7.738)\) under its own constant-mean normalization; its mean is \(1/6\), outside the fixed-mean experiment.

\begin{motionprop}[Individual exclusion at sampled carriers]\label{prop:slow-carriers}
At \((\rho,b,\mu)=(0.86,1/8,11/32)\), every admissible periodic gain has a positive score for each carrier \(f=k/100\) cycles/frame, \(k=1,\ldots,12\).
\end{motionprop}
\noindent The verifier \texttt{map\_individual.py} encloses \(\cos(2\pi f)\) by rational endpoints, then evaluates the variance and moment bounds over all modulation frequencies. The smallest of the twelve certified lower bounds exceeds \(0.0332\). At 0.13 the computed lower and upper bounds straddle zero. Each grid point from 0.14 to 0.49 admits a reversal, as do both original carriers. These results are pointwise. At \(0.15\) and \(0.20\) cycles/frame explicit gains give scores of approximately \(-0.138\) and \(-0.782\). Reducing just the slow angular frequency by \(10\%\) prevents its reversal (score at least \(+0.04836\)); increasing it by \(10\%\) permits a shared 200-frame waveform with scores about \((-0.055,-0.190)\).

For other one-at-a-time changes about the original point, reducing retention by \(10\%\) excludes slow-scene reversal; increasing retention by \(10\%\) produces a common witness. Lowering the floor by \(10\%\) permits joint reversal, while raising it retains joint exclusion. Raising the mean by \(10\%\) retains joint exclusion; at the lower mean the calculated bounds straddle zero. For the particular thirteen-frame waveform at retention \(0.95\), a \(10\%\) reduction in retention restores both positive signs. The corresponding increase lies outside the stable filter domain. These time constants describe the analytic filter and do not calibrate FlyVis or a biological delay.

\paragraph{Verification of finite-word lower bounds.}\label{sec:word-certificate}
Write \(d=(\mu-b)/(1-b)\), \(s=(1-b)^2/\mu^2\), and let \(w\) range over binary words of length \(k+1\) with probabilities \(p_w\). Let \(a_0\) be the most recent bit and \(a_\ell\) the bit \(\ell\) steps earlier. For the original spectral measure \(\nu=\sum_j e_j\delta_{x_j}\),
\[
 \sum_w p_w a_0=d,\qquad \int T_\ell\,d\nu=s\left(\sum_w p_w a_0a_\ell-d^2\right)\ (1\le\ell\le k),\qquad
 0\le \int 1\,d\nu\le V=sd(1-d).
\]
For \(H=H_A\) or a convex mixture of the two kernels, choose \(y_0,\ldots,y_k\) and \(h\) such that \(H(x)-\sum_{\ell=0}^k y_\ell T_\ell(x)\ge h\) on \([-1,1]\). Choose \(\alpha,\beta\) and a potential \(v\) on \(k\)-bit states. Compute the finite minimum
\[
 E=\min_w\left\{s\sum_{\ell=1}^k y_\ell a_0a_\ell-\alpha-\beta a_0-v(w_{\rm prefix})+v(w_{\rm suffix})\right\}.
\]
Averaging cancels the potentials by stationarity. Substitution yields the all-period bound
\[
 1+\int H\,d\nu\ \ge\ 1+\alpha+\beta d+E+V\min(0,y_0+h)-sd^2\sum_{\ell=1}^k y_\ell .
\]
A sampled linear program proposes coefficients. The verifier \texttt{word\_certificate.py} reads their rational values, enumerates the word inequalities and bounds the kernel residual using Bernstein coefficients after clearing its positive denominator. Verification is independent of the optimizer.

\subsection{From a tuning curve to a certified bound}\label{sec:tuning-certificate}

Write \(T(f)\) for the signed response to an unmodulated carrier at temporal frequency \(f\) and contrast gain \(\mu\), holding the spatial frequency and the readout fixed. For the second-order detector of Eq.~\eqref{thy:score}, \(T(f)\) is proportional to \(\sum_\ell w_\ell \sin(2\pi f\ell/F)\), where \(F\) is the display rate in frames/s. It is odd and \(F\)-periodic. Assume \(T(\nu)>0\) at the carrier. Grouping the two conjugate modulation sidebands gives the normalized kernel
\[
 H_\nu(\theta)=\frac{T(\nu+\theta)+T(\nu-\theta)}{2T(\nu)} .
\]
The discrete spectral powers of the mean-subtracted real gain weigh this kernel as in Eq.~\eqref{thy:transfer}. Their sum is bounded by
\(V_\ast=(g_{\max}-\mu)(\mu-b)/\mu^2\).
Consequently \(1+V_\ast\min(0,\inf_\theta H_\nu(\theta))\) is an all-period lower bound. Extending \(T\) periodically accounts for display aliasing. The same bound applies to a convex mixture of normalized kernels, giving a lower bound for the maximum of the corresponding scores.

\paragraph{Finding, then verifying, a stronger certificate.}
The range and mean constrain the autocorrelations beyond their total spectral power. Write these linear inequalities as \(L_h(M)\le B_h\). With a fixed scene weight \(\lambda\), take a dictionary of the variance bound, negative lag-product bounds, signed triangle inequalities and the six-frame inequality derived above. On a grid \(\theta_k\), solve the linear program
\[
 \min_{\eta\ge0}\sum_h\eta_h B_h,\qquad
 H_{\rm mix}(\theta_k)+\sum_h \eta_h L_h(T_0(x_k),\ldots,T_m(x_k))\ge0,\quad
 x_k=\cos(2\pi\theta_k/F).
\]
Here \(T_j\) inside \(L_h\) is a Chebyshev polynomial. We use the original scene weight, 479 candidate inequalities up to lag 18, and 2049 grid points covering the positive half-band. The solution selects 13 nonzero multipliers. Retaining their rounded rational values, we use Bernstein coefficient ratios on frequency subintervals to bound the residual at every frequency. If the residual bound is \(h<0\), we deduct \(|h|V_\ast\); a failed proposal can therefore give a valid but weak lower bound. This independent reconstruction uses the same certificate method as Table~\ref{thy:mult}; alternative dual optima and rounding can give different vectors.

\begin{center}\small
\begin{tabular}{@{}llr@{}}\toprule
Reference two-speed objective at \(\rho=0.86\) & Direction & Bound\\\midrule
Energy-only mixture, certified on all frequencies & lower & \(-0.23139\)\\
Moment-constrained mixture, independently fitted & lower & \(+0.02335\)\\
Best attained maximum in the deposited search & upper & \(+0.02443\)\\\bottomrule
\end{tabular}
\end{center}
The energy row uses a finite menu of convex mixture weights. The lower and upper entries are rounded outward. The gap between the moment bound and the finite gain is less than \(0.0011\) before rounding. For scene \(A\) alone, the energy-only bound at this retention is about \(-0.6423\). Over the stable retention range this relaxation changes sign twice: it is positive between approximately \(0.07315\) and \(0.78340\). These two zeros follow by minimizing the quadratic numerator of \(H+1/V_\ast\) over modulation-frequency cosine and testing the vertex and endpoints. The 4400- and 136-frame gains change sign near \(0.85876\) and \(0.85993\), respectively. A zero of a particular waveform or of a relaxation cannot by itself establish the first retention permitting reversal.

\paragraph{Measured tuning as input.}
For a tabulated positive-half-band curve, \texttt{certify.py --tuning} defines a second-order surrogate by piecewise-linear interpolation, odd reflection, and periodic extension. Oddness forces zero at DC and Nyquist; the release preserves empirical endpoint values separately. Between consecutive shifted knots of \(T(\nu+\theta)\) and \(T(\nu-\theta)\), the kernel is affine. Evaluating all knots and endpoints using the deposited decimal values as rational numbers therefore certifies its global minimum. For the independently measured 53-frequency curve of checkpoint 000 (50-Hz display, 10-ms integration), the all-period lower bound on the slow carrier is \(S_A\ge0.33716\). The minimizing modulation frequency is approximately 12.193~Hz. The corresponding bound for the fast carrier is approximately \(-9.598\), which leaves its sign open. The bound describes the specified second-order surrogate. Frequency interpolation, finite-duration measurement and the neural network's higher-order responses limit what it can establish about the actual FlyVis readout.

\section{Contrast modulation in a connectome-constrained fly visual system}\label{sec:pilot}
The original two-speed test fixed its stimuli and response rule before acquisition. The expanded panels characterize the same trained network. We selected model \texttt{flow/0000/000} from the public FlyVis 1.2.0 release by identifier. We used the released checkpoint \texttt{chkpt\_00000} and its trained parameters, with deterministic CPU inference, 32-bit floating point and an initial 10-ms Euler integration step. The network is the connectome-constrained model of Lappalainen et al.~\cite{flyvis}. The package includes the full checkpoint digest and the protocol recorded before measurement.

\paragraph{Model update and frequency range.}
The released configuration of checkpoint 000 specifies a training data step of 20~ms. We take the corresponding discrete update as the primary update for the results below. The original pilot used 10~ms. The official implementation advances activity by forward Euler with denominator $\max(\tau_i,\Delta t)$ for cell type $i$. Of 65 released cell-type time constants, 51 are below 20~ms and none are below 10~ms in checkpoint 000. Refinement from 10 to 5 or 2.5~ms keeps the denominator fixed. Comparing any of these with 20~ms also changes the effective time constant for the clipped types. The exported checkpoint supplies the trained parameters. Its accompanying configuration specifies the step without providing a per-update training log. The deposited clock comparison holds the duration of adaptation and of observation fixed in seconds. An input that repeats each 50-Hz frame twice on the 100-Hz display checks the clock conversion. A second input advances the carrier at each 100-Hz frame. The pulse schedules retain their 20-ms gain updates. Smooth sinusoidal gains are sampled at the native display rate.

For the primary frequency range, the carrier and all nonzero-power sidebands must fall within $\pm12$~Hz after folding the sidebands about the display Nyquist frequency. Lines below a relative power tolerance of $10^{-10}$ are treated as numerical zeros. At each phase the oriented constant response must attain at least $10\%$ of the matching tuning peak. We show the original panel as a diagnostic even when a carrier, sideband or control falls outside these limits. The diagnostic tables report the raw activity and its scale relative to the matching tuning peak.

\paragraph{Fresh retinal inputs.}
On a hexagonal retina of 721 columns we supplied the same luminance to all eight receptor inputs of a column. The projected horizontal lattice index is \(v\). For movement sign \(d\in\{-1,+1\}\), display frame \(n\), and initial phase \(\phi\), we set
\[
  I_{v,n}=\tfrac12+0.37\,g_n
            \cos\!\left(2\pi v/12-d(\omega n+\phi)\right).
\]
The two values of \(d\) yield spatially mirrored movies. At 50~Hz each display frame lasted 20~ms, corresponding to two updates in the initial 10-ms run. The wavelength of 12 projected column steps and phases \(2\pi\times0.137\) and \(2\pi\times0.419\) differ from the two-delay calibration movie. We retained its temporal increments, giving temporal frequencies of \(6.69\) and \(15.20\) Hz (respectively \(80.32\) and \(182.45\) projected column steps/s). A third constant-gain grating at \(2.08\) Hz calibrated the orientation convention. No visual-angle calibration or fit to animal data enters these units. The input files can be regenerated from integer frame indices and the listed constants alone.

\paragraph{A direction estimate from the stimulus pixels.}
Over one complete spatial wavelength let \(z_n\) be the complex spatial Fourier coefficient of the mean-subtracted frame at the carrier frequency. For the grating above,
\(z_n=(0.37/2)g_n\exp[-id(\omega n+\phi)]\).
Since \(g_n>0\) and \(0<\omega<\pi\), the signed increment \(-\arg(z_{n+1}\overline{z_n})\) equals \(d\omega\) at every frame transition. This gives a phase-based reference for horizontal translation on these gratings, with no access to the neural outputs. We evaluated it on the stored, single-precision retinal pixels, using twelve contiguous columns and including adaptation. It recovered the physical direction on all \PhaseFramePairs{} consecutive frame pairs in \PhaseMovieCount{} movies. The maximum absolute angular error was \(\PhaseAngleError\) radians per frame. Thus a negative T4/T5 response can occur in a movie whose original direction is recoverable from every adjacent pair of frames.

\paragraph{Contrast waveforms.}
All six nonconstant waveforms had minimum gain \(1/8\) and mean \(11/32\). In three eight-frame sequences, two peaks of unit gain were separated by four frames, by alternating gaps of three and five frames, or by one and seven frames (adjacent peaks). These waveforms share a peak-to-floor gain difference of \(7/8\) and a high-contrast duty cycle of \(1/4\). Uniformly spaced peaks repeat at \(50/4=12.5\)~Hz. The two uneven patterns repeat at \(50/8=6.25\)~Hz and distribute their power among different harmonics. A fourth waveform arranges the same levels and duty cycle in mixed six- and nineteen-frame blocks over 136 frames. A fifth has one peak of \(25/32\) every three frames (\(50/3\)~Hz), giving a peak-to-floor difference of \(21/32\). The thirteen-frame waveform has three unit peaks and one intermediate frame at \(11/32\). The exact frame sequences appear in Tables~\ref{thy:delay-table} and~\ref{thy:lp-witness} and their accompanying text. We also evaluated constant gain \(\mu\) at each speed. These choices preceded measurement of the network responses. Each condition started after one second of uniform gray, followed by 136 frames (2.72~s) of its own grating and schedule. We then scored whole gain periods, covering 272 or 273 display frames (5.44 or 5.46~s). The grating continued across every gain cycle. For every comparison we used the constant control with the same scene, phase, direction and number of scored frames.

\paragraph{Directional readout and decision rule.}
We averaged post-integration membrane activities over the 91 central cells of each subtype \(\mathrm{T4a},\mathrm{T4b},\mathrm{T5a},\mathrm{T5b}\) (hexagonal radius five), and over the integration updates within each display frame. For each direction we computed \(R=(\overline{\mathrm{T4b}}+\overline{\mathrm{T5b}}-\overline{\mathrm{T4a}}-\overline{\mathrm{T5a}})/2\). For each phase the mirror difference was \(D=(\langle R_{+}\rangle-\langle R_{-}\rangle)/2\). Mirroring removes any common offset between the two opponent populations. A slow calibration grating set one global orientation sign. Its two phases had to agree, and the oriented constant-gain signal for each tested speed had to exceed \(10^{-6}\) activity units at both phases. We normalized each response by its matched constant-gain \(D\). A schedule reversed a scene only when both phase ratios were negative and controls passed. A shared reversal required that same schedule to reverse both scenes. The two phases and opposite directions are controlled presentations of a deterministic network. We report their measured variation descriptively.

\subsection{Measured responses}\label{sec:flyresults}
At the configured 20-ms update, each of the \SmoothCount{} sinusoidally modulated gratings in the primary panel gave a positive directional response at both initial phases. The same panel preserved direction at 10~ms. Across well-driven carriers, the full-range contrast exponents spanned \FullSlopeLow{}--\FullSlopeHigh{} (Section~\ref{sec:contrast-probe}). In the 4-Hz carrier experiment, adding the sidebands at 2 and 6~Hz produced a smaller response than the sum of the three individually measured responses (Table~\ref{tab:component-addition}). The following measurements report signed mirror differences on the tuning-peak scale and retain the phase-specific observations.

\paragraph{Diagnostic responses to the original waveforms.}
The independent slow calibration yielded mirror differences \(+0.041905\) and \(+0.041853\) at the two phases. Both constant-gain controls had positive mirror differences at both scoring durations. On the 272-frame window the respective values were \(+0.076922,+0.076899\) on scene \(A\) and \(+0.005347,+0.005351\) on scene \(B\). Thus the fast unmodulated grating produced a consistently smaller measurable response.

\begin{table}[htbp]\centering\small
\caption{Original 10-ms FlyVis panel. The 15.20-Hz fast carrier is diagnostic. Raw \(D\) is averaged across the two phases in membrane-activity units. Normalized entries give the two phase-specific scores \(D_g/D_\mu\), ordered \(0.137,0.419\) turns, using duration-matched controls. Negative entries in both phases satisfy the reversal criterion. \(P\) counts frames in the stored cycle. The uniform eight-frame sequence repeats after four frames.}
\label{tab:fly-score}
\setlength{\tabcolsep}{3.2pt}
\begin{tabular}{@{}lr rr rr@{}}\toprule
 & & \multicolumn{2}{c}{Scene \(A\), 6.69 Hz} & \multicolumn{2}{c}{Scene \(B\), 15.20 Hz}\\
\cmidrule(lr){3-4}\cmidrule(lr){5-6}
Gain & \(P\) & Raw \(D\) & Phase scores & Raw \(D\) & Phase scores\\\midrule
Constant & 1 & $+0.07691$ & $+1.000,\ +1.000$ & $+0.00535$ & $+1.000,\ +1.000$ \\
Uniform peaks & 8 & $+0.03183$ & $+0.414,\ +0.413$ & $+0.01609$ & $+3.015,\ +3.001$ \\
Alternating gaps 3, 5 & 8 & $+0.04851$ & $+0.632,\ +0.630$ & $-0.01647$ & $-3.072,\ -3.086$ \\
Adjacent peaks & 8 & $+0.05046$ & $+0.654,\ +0.658$ & $+0.02416$ & $+4.531,\ +4.502$ \\
Mixed 6/19-frame blocks & 136 & $+0.05530$ & $+0.721,\ +0.717$ & $+0.02643$ & $+4.924,\ +4.956$ \\
One peak in three & 3 & $+0.06392$ & $+0.831,\ +0.831$ & $-0.01537$ & $-2.877,\ -2.877$ \\
Three-level gain & 13 & $+0.05715$ & $+0.741,\ +0.745$ & $+0.02776$ & $+5.197,\ +5.197$ \\
\bottomrule\end{tabular}
\end{table}

All six nonconstant gains gave a positive slow-grating response at each phase. On the fast diagnostic grating, alternating gaps of three and five frames between peaks and one peak every three frames gave negative responses at both phases. Their signed phase means were \FastEightPercent{}\% and \FastThreePercent{}\% of the 10-ms tuning peak. The 272-frame unmodulated fast response was \FastControlPercent{}\% of peak, below the two-phase strength criterion. None of the six schedules produced a shared reversal in this checkpoint.

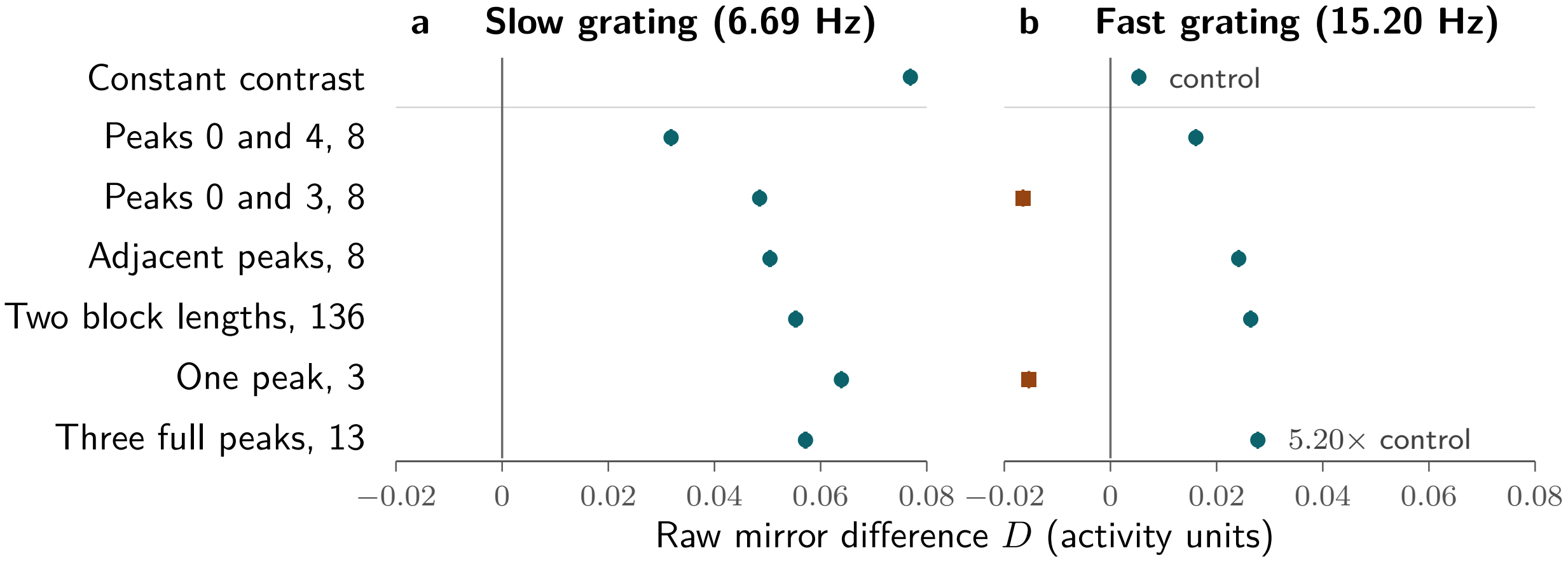
\begin{figure}[tbp]\centering
\resizebox{\linewidth}{!}{%
\begin{tikzpicture}[x=1cm,y=0.57cm,every node/.style={font=\sffamily\small}]
\definecolor{pilotPOS}{RGB}{12,99,108}
\definecolor{pilotNEG}{RGB}{150,68,17}
\begin{scope}[xshift=0cm]
\node[anchor=west,font=\sffamily\bfseries\small] at (0,7.87) {a \quad Slow grating (6.69 Hz)};
\draw[black!17] (0,6.5) -- (5,6.5);
\draw[black!58,line width=.6pt] (1,.7) -- (1,7.32);
\draw[black!68] (0.000,.65) -- (0.000,.48) node[below,font=\sffamily\scriptsize] {$-0.02$};
\draw[black!68] (1.000,.65) -- (1.000,.48) node[below,font=\sffamily\scriptsize] {$0$};
\draw[black!68] (2.000,.65) -- (2.000,.48) node[below,font=\sffamily\scriptsize] {$0.02$};
\draw[black!68] (3.000,.65) -- (3.000,.48) node[below,font=\sffamily\scriptsize] {$0.04$};
\draw[black!68] (4.000,.65) -- (4.000,.48) node[below,font=\sffamily\scriptsize] {$0.06$};
\draw[black!68] (5.000,.65) -- (5.000,.48) node[below,font=\sffamily\scriptsize] {$0.08$};
\draw[black!68,line width=.5pt] (0,.65) -- (5,.65);
\node[anchor=east,font=\sffamily\small] at (-.15,7) {Constant contrast};
\draw[pilotPOS,line width=.68pt] (4.84493,6.860) -- (4.84493,7.140) (4.84610,6.860) -- (4.84610,7.140) (4.84493,7) -- (4.84610,7);
\fill[pilotPOS] (4.84552,7) circle (2.05pt);
\node[anchor=east,font=\sffamily\small] at (-.15,6) {Peaks 0 and 4, 8};
\draw[pilotPOS,line width=.68pt] (2.58955,5.860) -- (2.58955,6.140) (2.59339,5.860) -- (2.59339,6.140) (2.58955,6) -- (2.59339,6);
\fill[pilotPOS] (2.59147,6) circle (2.05pt);
\node[anchor=east,font=\sffamily\small] at (-.15,5) {Peaks 0 and 3, 8};
\draw[pilotPOS,line width=.68pt] (3.42206,4.860) -- (3.42206,5.140) (3.42896,4.860) -- (3.42896,5.140) (3.42206,5) -- (3.42896,5);
\fill[pilotPOS] (3.42551,5) circle (2.05pt);
\node[anchor=east,font=\sffamily\small] at (-.15,4) {Adjacent peaks, 8};
\draw[pilotPOS,line width=.68pt] (3.51606,3.860) -- (3.51606,4.140) (3.52996,3.860) -- (3.52996,4.140) (3.51606,4) -- (3.52996,4);
\fill[pilotPOS] (3.52301,4) circle (2.05pt);
\node[anchor=east,font=\sffamily\small] at (-.15,3) {Two block lengths, 136};
\draw[pilotPOS,line width=.68pt] (3.75744,2.860) -- (3.75744,3.140) (3.77295,2.860) -- (3.77295,3.140) (3.75744,3) -- (3.77295,3);
\fill[pilotPOS] (3.76520,3) circle (2.05pt);
\node[anchor=east,font=\sffamily\small] at (-.15,2) {One peak, 3};
\draw[pilotPOS,line width=.68pt] (4.19322,1.860) -- (4.19322,2.140) (4.19832,1.860) -- (4.19832,2.140) (4.19322,2) -- (4.19832,2);
\fill[pilotPOS] (4.19577,2) circle (2.05pt);
\node[anchor=east,font=\sffamily\small] at (-.15,1) {Three full peaks, 13};
\draw[pilotPOS,line width=.68pt] (3.85000,0.860) -- (3.85000,1.140) (3.86494,0.860) -- (3.86494,1.140) (3.85000,1) -- (3.86494,1);
\fill[pilotPOS] (3.85747,1) circle (2.05pt);
\end{scope}
\begin{scope}[xshift=5.73cm]
\node[anchor=west,font=\sffamily\bfseries\small] at (0,7.87) {b \quad Fast grating (15.20 Hz)};
\draw[black!17] (0,6.5) -- (5,6.5);
\draw[black!58,line width=.6pt] (1,.7) -- (1,7.32);
\draw[black!68] (0.000,.65) -- (0.000,.48) node[below,font=\sffamily\scriptsize] {$-0.02$};
\draw[black!68] (1.000,.65) -- (1.000,.48) node[below,font=\sffamily\scriptsize] {$0$};
\draw[black!68] (2.000,.65) -- (2.000,.48) node[below,font=\sffamily\scriptsize] {$0.02$};
\draw[black!68] (3.000,.65) -- (3.000,.48) node[below,font=\sffamily\scriptsize] {$0.04$};
\draw[black!68] (4.000,.65) -- (4.000,.48) node[below,font=\sffamily\scriptsize] {$0.06$};
\draw[black!68] (5.000,.65) -- (5.000,.48) node[below,font=\sffamily\scriptsize] {$0.08$};
\draw[black!68,line width=.5pt] (0,.65) -- (5,.65);
\draw[pilotPOS,line width=.68pt] (1.26734,6.860) -- (1.26734,7.140) (1.26756,6.860) -- (1.26756,7.140) (1.26734,7) -- (1.26756,7);
\fill[pilotPOS] (1.26745,7) circle (2.05pt);
\node[anchor=west,font=\sffamily\scriptsize,text=black!75] at (1.4175,7) {control};
\draw[pilotPOS,line width=.68pt] (1.80284,5.860) -- (1.80284,6.140) (1.80603,5.860) -- (1.80603,6.140) (1.80284,6) -- (1.80603,6);
\fill[pilotPOS] (1.80444,6) circle (2.05pt);
\draw[pilotNEG,line width=.68pt] (0.17426,4.860) -- (0.17426,5.140) (0.17863,4.860) -- (0.17863,5.140) (0.17426,5) -- (0.17863,5);
\fill[pilotNEG] (0.17645,5) +(-2pt,-2pt) rectangle +(2pt,2pt);
\draw[pilotPOS,line width=.68pt] (2.20467,3.860) -- (2.20467,4.140) (2.21124,3.860) -- (2.21124,4.140) (2.20467,4) -- (2.21124,4);
\fill[pilotPOS] (2.20795,4) circle (2.05pt);
\draw[pilotPOS,line width=.68pt] (2.31639,2.860) -- (2.31639,3.140) (2.32615,2.860) -- (2.32615,3.140) (2.31639,3) -- (2.32615,3);
\fill[pilotPOS] (2.32127,3) circle (2.05pt);
\draw[pilotNEG,line width=.68pt] (0.23152,1.860) -- (0.23152,2.140) (0.23170,1.860) -- (0.23170,2.140) (0.23152,2) -- (0.23170,2);
\fill[pilotNEG] (0.23161,2) +(-2pt,-2pt) rectangle +(2pt,2pt);
\draw[pilotPOS,line width=.68pt] (2.38793,0.860) -- (2.38793,1.140) (2.38846,0.860) -- (2.38846,1.140) (2.38793,1) -- (2.38846,1);
\fill[pilotPOS] (2.38819,1) circle (2.05pt);
\node[anchor=west,font=\sffamily\scriptsize,text=black!75] at (2.5382,1) {$5.20\times$ control};
\end{scope}
\node at (5.36,-.62) {Raw mirror difference $D$ (activity units)};
\end{tikzpicture}}
\caption{FlyVis directional responses in raw model activity units on a common horizontal scale.
Row labels give the waveform and its period in display frames.
Markers show the two-phase mean. End ticks give the phase range, often narrower than a marker.
Circles indicate positive responses and squares indicate reversals.
The constant row shows the 272-frame baseline. Ratios use controls matched by phase and window length.
Scene B is diagnostic. The two negative responses in that panel have phase means of \FastEightPercent{}\% and \FastThreePercent{}\% of the 10-ms tuning peak.}
\label{fig:fly-pilot}
\end{figure}

The absolute scale across speeds and the phase ranges are shown in Figure~\ref{fig:fly-pilot}.

Figure~\ref{fig:sideband-panel} relates these signs to the temporal frequencies in the movies. For each waveform, the second-order calculation weights the signed constant-gain tuning curve by the power in each stimulus component and sums the contributions. The three-frame pulse train moves some power to the backward side of the tuning curve, where the diagnostic fast carrier has a negative contribution. The sign of the sum agrees with the network readout for each of the six waveforms at each speed. The response magnitudes differ, including for both waveforms that reverse the fast response.

\begin{figure}[tbp]\centering
\resizebox{\linewidth}{!}{%
\begin{tikzpicture}[x=1cm,y=1cm,every node/.style={font=\sffamily\scriptsize}]
\definecolor{sbcurve}{RGB}{56,75,81}\definecolor{sbpos}{RGB}{17,110,111}
\definecolor{sbneg}{RGB}{157,62,32}
\node[anchor=west,] at (-0.6200,3.7800) {\textbf{a}\quad Tuning and stimulus spectrum};
\draw[black!35,densely dotted] (0.0000,2.4500)--(5.6000,2.4500);
\draw[black!55] (0.0000,1.5900)--(0.0000,3.3100);
\draw[black!55] (-0.0600,1.7140)--(0.0000,1.7140);
\node[anchor=east,] at (-0.1000,1.7140) {$-0.08$};
\draw[black!55] (-0.0600,2.4500)--(0.0000,2.4500);
\node[anchor=east,] at (-0.1000,2.4500) {$0$};
\draw[black!55] (-0.0600,3.1860)--(0.0000,3.1860);
\node[anchor=east,] at (-0.1000,3.1860) {$0.08$};
\draw[sbcurve,line width=.8pt] plot coordinates {(0.0000,2.4500) (0.0560,2.4496) (0.1120,2.4484) (0.1680,2.4471) (0.2240,2.4458) (0.2800,2.4446) (0.3360,2.4433) (0.3920,2.4420) (0.4480,2.4406) (0.5040,2.4391) (0.5600,2.4373) (0.6160,2.4353) (0.6720,2.4331) (0.7280,2.4306) (0.7840,2.4277) (0.8400,2.4245) (0.8960,2.4206) (0.9520,2.4160) (1.0080,2.4108) (1.0640,2.4049) (1.0971,2.4008) (1.1200,2.3978) (1.1760,2.3894) (1.2320,2.3791) (1.2880,2.3660) (1.3440,2.3502) (1.4000,2.3308) (1.4560,2.3077) (1.5120,2.2798) (1.5680,2.2468) (1.6240,2.2074) (1.6800,2.1612) (1.7360,2.1081) (1.7920,2.0475) (1.8480,1.9805) (1.9040,1.9117) (1.9600,1.8429) (2.0160,1.7776) (2.0504,1.7424) (2.0720,1.7224) (2.1280,1.6818) (2.1840,1.6604) (2.2400,1.6631) (2.2960,1.6914) (2.3520,1.7473) (2.4080,1.8265) (2.4640,1.9172) (2.5200,2.0042) (2.5760,2.0762) (2.6320,2.1328) (2.6880,2.1923) (2.7440,2.2928) (2.8000,2.4500) (2.8560,2.6072) (2.9120,2.7077) (2.9680,2.7672) (3.0240,2.8238) (3.0800,2.8958) (3.1360,2.9828) (3.1920,3.0735) (3.2480,3.1527) (3.3040,3.2086) (3.3600,3.2369) (3.4160,3.2396) (3.4720,3.2182) (3.5280,3.1776) (3.5496,3.1576) (3.5840,3.1224) (3.6400,3.0571) (3.6960,2.9883) (3.7520,2.9195) (3.8080,2.8525) (3.8640,2.7919) (3.9200,2.7388) (3.9760,2.6926) (4.0320,2.6532) (4.0880,2.6202) (4.1440,2.5923) (4.2000,2.5692) (4.2560,2.5498) (4.3120,2.5340) (4.3680,2.5209) (4.4240,2.5106) (4.4800,2.5022) (4.5029,2.4992) (4.5360,2.4951) (4.5920,2.4892) (4.6480,2.4840) (4.7040,2.4794) (4.7600,2.4755) (4.8160,2.4723) (4.8720,2.4694) (4.9280,2.4669) (4.9840,2.4647) (5.0400,2.4627) (5.0960,2.4609) (5.1520,2.4594) (5.2080,2.4580) (5.2640,2.4567) (5.3200,2.4554) (5.3760,2.4542) (5.4320,2.4529) (5.4880,2.4516) (5.5440,2.4504) (5.6000,2.4500)};
\draw[sbpos,line width=.7pt] (3.5496,2.4500)--(3.5496,3.1576);
\filldraw[fill=sbpos,draw=white,line width=.35pt] (3.5496,3.1576) circle (3.4000pt);
\draw[sbpos,line width=.7pt] (5.4163,2.4500)--(5.4163,2.4533);
\filldraw[fill=sbpos,draw=white,line width=.35pt] (5.4163,2.4533) circle (2.1636pt);
\draw[sbneg,line width=.7pt] (1.6830,2.4500)--(1.6830,2.1584);
\filldraw[fill=sbneg,draw=white,line width=.35pt] (1.6830,2.1584) circle (2.1636pt);
\node[anchor=west,] at (0.1200,3.3600) {A: 6.69 Hz};
\draw[black!55] (0.0000,1.5900)--(0.0000,1.5400);
\draw[black!55] (1.4000,1.5900)--(1.4000,1.5400);
\draw[black!55] (2.8000,1.5900)--(2.8000,1.5400);
\draw[black!55] (4.2000,1.5900)--(4.2000,1.5400);
\draw[black!55] (5.6000,1.5900)--(5.6000,1.5400);
\draw[black!35,densely dotted] (0.0000,0.1200)--(5.6000,0.1200);
\draw[black!55] (0.0000,-0.7400)--(0.0000,0.9800);
\draw[black!55] (-0.0600,-0.6160)--(0.0000,-0.6160);
\node[anchor=east,] at (-0.1000,-0.6160) {$-0.08$};
\draw[black!55] (-0.0600,0.1200)--(0.0000,0.1200);
\node[anchor=east,] at (-0.1000,0.1200) {$0$};
\draw[black!55] (-0.0600,0.8560)--(0.0000,0.8560);
\node[anchor=east,] at (-0.1000,0.8560) {$0.08$};
\draw[sbcurve,line width=.8pt] plot coordinates {(0.0000,0.1200) (0.0560,0.1196) (0.1120,0.1184) (0.1680,0.1171) (0.2240,0.1158) (0.2800,0.1146) (0.3360,0.1133) (0.3920,0.1120) (0.4480,0.1106) (0.5040,0.1091) (0.5600,0.1073) (0.6160,0.1053) (0.6720,0.1031) (0.7280,0.1006) (0.7840,0.0977) (0.8400,0.0945) (0.8960,0.0906) (0.9520,0.0860) (1.0080,0.0808) (1.0640,0.0749) (1.0971,0.0708) (1.1200,0.0678) (1.1760,0.0594) (1.2320,0.0491) (1.2880,0.0360) (1.3440,0.0202) (1.4000,0.0008) (1.4560,-0.0223) (1.5120,-0.0502) (1.5680,-0.0832) (1.6240,-0.1226) (1.6800,-0.1688) (1.7360,-0.2219) (1.7920,-0.2825) (1.8480,-0.3495) (1.9040,-0.4183) (1.9600,-0.4871) (2.0160,-0.5524) (2.0504,-0.5876) (2.0720,-0.6076) (2.1280,-0.6482) (2.1840,-0.6696) (2.2400,-0.6669) (2.2960,-0.6386) (2.3520,-0.5827) (2.4080,-0.5035) (2.4640,-0.4128) (2.5200,-0.3258) (2.5760,-0.2538) (2.6320,-0.1972) (2.6880,-0.1377) (2.7440,-0.0372) (2.8000,0.1200) (2.8560,0.2772) (2.9120,0.3777) (2.9680,0.4372) (3.0240,0.4938) (3.0800,0.5658) (3.1360,0.6528) (3.1920,0.7435) (3.2480,0.8227) (3.3040,0.8786) (3.3600,0.9069) (3.4160,0.9096) (3.4720,0.8882) (3.5280,0.8476) (3.5496,0.8276) (3.5840,0.7924) (3.6400,0.7271) (3.6960,0.6583) (3.7520,0.5895) (3.8080,0.5225) (3.8640,0.4619) (3.9200,0.4088) (3.9760,0.3626) (4.0320,0.3232) (4.0880,0.2902) (4.1440,0.2623) (4.2000,0.2392) (4.2560,0.2198) (4.3120,0.2040) (4.3680,0.1909) (4.4240,0.1806) (4.4800,0.1722) (4.5029,0.1692) (4.5360,0.1651) (4.5920,0.1592) (4.6480,0.1540) (4.7040,0.1494) (4.7600,0.1455) (4.8160,0.1423) (4.8720,0.1394) (4.9280,0.1369) (4.9840,0.1347) (5.0400,0.1327) (5.0960,0.1309) (5.1520,0.1294) (5.2080,0.1280) (5.2640,0.1267) (5.3200,0.1254) (5.3760,0.1242) (5.4320,0.1229) (5.4880,0.1216) (5.5440,0.1204) (5.6000,0.1200)};
\draw[sbpos,line width=.7pt] (4.5029,0.1200)--(4.5029,0.1692);
\filldraw[fill=sbpos,draw=white,line width=.35pt] (4.5029,0.1692) circle (3.4000pt);
\draw[sbneg,line width=.7pt] (0.7696,0.1200)--(0.7696,0.0984);
\filldraw[fill=sbneg,draw=white,line width=.35pt] (0.7696,0.0984) circle (2.1636pt);
\draw[sbneg,line width=.7pt] (2.6362,0.1200)--(2.6362,-0.1927);
\filldraw[fill=sbneg,draw=white,line width=.35pt] (2.6362,-0.1927) circle (2.1636pt);
\node[anchor=west,] at (0.1200,1.0300) {B: 15.20 Hz};
\draw[black!55] (0.0000,-0.7400)--(0.0000,-0.7900);
\node[anchor=north,] at (0.0000,-0.8300) {$-25$};
\draw[black!55] (1.4000,-0.7400)--(1.4000,-0.7900);
\node[anchor=north,] at (1.4000,-0.8300) {$-12.5$};
\draw[black!55] (2.8000,-0.7400)--(2.8000,-0.7900);
\node[anchor=north,] at (2.8000,-0.8300) {$0$};
\draw[black!55] (4.2000,-0.7400)--(4.2000,-0.7900);
\node[anchor=north,] at (4.2000,-0.8300) {$12.5$};
\draw[black!55] (5.6000,-0.7400)--(5.6000,-0.7900);
\node[anchor=north,] at (5.6000,-0.8300) {$25$};
\node[anchor=center,] at (2.8000,-1.3700) {Signed temporal frequency (Hz)};
\node[anchor=west,] at (6.0500,3.7800) {\textbf{b}\quad Signed response ratios};
\node[anchor=center,] at (9.7500,3.1800) {Slow A};
\node[anchor=center,] at (12.2500,3.1800) {Fast B};
\node[anchor=west,] at (6.1800,2.7000) {Gain};
\node[anchor=center,] at (9.1500,2.7000) {Spectral};
\node[anchor=center,] at (10.3500,2.7000) {FlyVis};
\node[anchor=center,] at (11.6500,2.7000) {Spectral};
\node[anchor=center,] at (12.8500,2.7000) {FlyVis};
\draw[black!45] (6.1600,2.4700)--(13.3400,2.4700);
\node[anchor=west,] at (6.1800,2.1500) {P8, peaks 0,4};
\node[anchor=center,text=sbcurve] at (9.1500,2.1500) {$+0.55$};
\node[anchor=center,text=sbcurve] at (10.3500,2.1500) {$+0.41$};
\node[anchor=center,text=sbcurve] at (11.6500,2.1500) {$+2.36$};
\node[anchor=center,text=sbcurve] at (12.8500,2.1500) {$+3.01$};
\node[anchor=west,] at (6.1800,1.6500) {P8, peaks 0,3};
\node[anchor=center,text=sbcurve] at (9.1500,1.6500) {$+0.73$};
\node[anchor=center,text=sbcurve] at (10.3500,1.6500) {$+0.63$};
\node[anchor=center,text=sbneg,font=\sffamily\bfseries\scriptsize] at (11.6500,1.6500) {$-1.24$};
\node[anchor=center,text=sbneg,font=\sffamily\bfseries\scriptsize] at (12.8500,1.6500) {$-3.08$};
\node[anchor=west,] at (6.1800,1.1500) {P8, peaks 0,1};
\node[anchor=center,text=sbcurve] at (9.1500,1.1500) {$+0.89$};
\node[anchor=center,text=sbcurve] at (10.3500,1.1500) {$+0.66$};
\node[anchor=center,text=sbcurve] at (11.6500,1.1500) {$+5.08$};
\node[anchor=center,text=sbcurve] at (12.8500,1.1500) {$+4.52$};
\node[anchor=west,] at (6.1800,0.6500) {P136, two blocks};
\node[anchor=center,text=sbcurve] at (9.1500,0.6500) {$+0.82$};
\node[anchor=center,text=sbcurve] at (10.3500,0.6500) {$+0.72$};
\node[anchor=center,text=sbcurve] at (11.6500,0.6500) {$+4.29$};
\node[anchor=center,text=sbcurve] at (12.8500,0.6500) {$+4.94$};
\node[anchor=west,] at (6.1800,0.1500) {P3, one peak};
\node[anchor=center,text=sbcurve] at (9.1500,0.1500) {$+0.83$};
\node[anchor=center,text=sbcurve] at (10.3500,0.1500) {$+0.83$};
\node[anchor=center,text=sbneg,font=\sffamily\bfseries\scriptsize] at (11.6500,0.1500) {$-1.75$};
\node[anchor=center,text=sbneg,font=\sffamily\bfseries\scriptsize] at (12.8500,0.1500) {$-2.88$};
\node[anchor=west,] at (6.1800,-0.3500) {P13, three peaks$^{*}$};
\node[anchor=center,text=sbcurve] at (9.1500,-0.3500) {$+0.82$};
\node[anchor=center,text=sbcurve] at (10.3500,-0.3500) {$+0.74$};
\node[anchor=center,text=sbcurve] at (11.6500,-0.3500) {$+4.46$};
\node[anchor=center,text=sbcurve] at (12.8500,-0.3500) {$+5.20$};
\node[anchor=west,] at (6.1800,-0.9100) {$^{*}$Three unit peaks and one intermediate frame.};
\end{tikzpicture}}
\caption{Incomplete stroboscopic sampling in checkpoint 000. (a) The line is the signed constant-gain tuning curve in activity units. Dots locate all three temporal components of the moving grating under the P3 gain. Dot area is proportional to normalized Fourier power; color denotes the sign of the contribution. On the fast carrier the negative-frequency sideband outweighs the carrier. (b) Ratios to the constant control for each scene. The spectral column sums tuning times power over all modes. FlyVis gives the phase-averaged measured ratio; each displayed sign holds at both phases. The 15.20-Hz carrier is diagnostic. The negative observed means for P8 (peaks 0,3) and P3 are \FastEightPercent{}\% and \FastThreePercent{}\% of the same-clock tuning peak.}
\label{fig:sideband-panel}\end{figure}

\paragraph{Checks on the measurement.} A separate analysis regenerated the 60 phase/direction sequences (15 conditions, four presentations per condition), checked the saved luminances and reconstructed all readouts from the archived cell-type means. An additional replay of the rightward 136-frame waveform on scene \(A\) at phase \(0.137\) used the public \texttt{Network.simulate} entry point. All four population traces over 272 display frames agreed with the archived outputs at the stored precision.

\subsection{Display and integration clocks}\label{sec:clockcheck}
We use the 20-ms update as the primary computer-vision setting because the released flow-task configuration samples inputs and sets the training integration interval at 20 ms. Lappalainen et al.~\cite{flyvis} integrated responses to circular flashes and moving edges at 5~ms. For clustering, they computed central-column responses to naturalistic Sintel clips at 10~ms (Methods, Model characterization). In the Model training section they report that steps below 20~ms yielded no qualitative improvement in task performance or in the realism of tuning predictions. Here we ask whether the sign of the directional response to a gray gap is stable across steps (Table~\ref{tab:clock-effects}). With the weights fixed, a change of step changes the number of Euler updates per display frame and can change which time constants the simulator clips. Holding the physical movie fixed isolates these effects from display sampling.
\begin{table}[tbp]\centering\small
\caption{Effect of the integration step in checkpoint 000 at a fixed 50-Hz display. Each peak percentage uses the signed phase mean and the same step and wavelength's positive tuning maximum at 0.5--12 Hz. The no-gap percentages divide phase means. The criterion is evaluated separately at each of the two measured phases.}\label{tab:clock-effects}
\begin{tabular}{@{}lrrr@{}}\toprule
Measurement & 20 ms & 10 ms & 5 ms\\
\midrule
Fast P3, diagnostic (\% of peak, $\lambda=12$) & $-0.3$ & $-17.9$ & $-27.7$\\
Gray gap (\% of peak, $\lambda=12$) & $-34.8$ & $-21.9$ & $-1.1$\\
Gray gap (\% of no gap, $\lambda=12$) & $-23.3$ & $-10.9$ & $-0.5$\\
Gray gap (\% of peak, $\lambda=16$) & $-36.1$ & $-27.4$ & $-7.2$\\
Gray gap (\% of no gap, $\lambda=16$) & $-24.0$ & $-14.4$ & $-3.7$\\
Gray-gap criterion at both wavelengths & pass & pass & fail\\
Full-range gain exponent at peak carrier, $\lambda=12$ & 0.79 & 0.97 & 1.02\\
Three-tone residual (\% of peak, $\lambda=12$) & $-44.0$ & $-48.1$ & $-47.6$\\
\bottomrule\end{tabular}\end{table}
The fast diagnostic uses the 15.2-Hz grating with one bright frame in three. The gray gap lasts 80 ms. The exponent at the peak carrier uses the measured full-range log--log slopes, interpolated in frequency when the peak falls between measured carriers. The three-tone residual subtracts the three individually measured responses from the response to their sum (4-Hz carrier, 2-Hz modulation).
\begin{table}[tbp]\centering\small
\caption{Sinusoidal contrast probes for checkpoint 000. Each carrier $f$ and modulation frequency $m$ produces stimulus lines at $f$ and $f\pm m$. Signed means $D_g$ and $D_\mu$ are in membrane-activity units. The two ratios divide within phase by its duration-matched constant. The final column is the weaker phase's constant as a percentage of the same-clock tuning peak. At 100~Hz, a dagger denotes the maximum sampled over 0.5--12~Hz only.}\label{tab:clock-inband}
\setlength{\tabcolsep}{4pt}\begin{tabular}{@{}rrrrrrrrr@{}}\toprule
Display & Step & $f$ & $m$ & $D_g$ & $D_\mu$ & \multicolumn{2}{c}{Phase ratios} & Control\\
(Hz) & (ms) & (Hz) & (Hz) & & & 0.137 & 0.419 & (\%)\\\midrule
50 & 20 & 4 & 1 & $+0.1043$ & $+0.1078$ & $+0.969$ & $+0.966$ & 63.0\\
50 & 20 & 6 & 2 & $+0.1556$ & $+0.1647$ & $+0.949$ & $+0.941$ & 96.3\\
50 & 20 & 9 & 3 & $+0.1281$ & $+0.1303$ & $+0.985$ & $+0.982$ & 76.2\\
\midrule
50 & 10 & 4 & 1 & $+0.0747$ & $+0.0763$ & $+0.978$ & $+0.979$ & 88.9\\
50 & 10 & 6 & 2 & $+0.0822$ & $+0.0835$ & $+0.982$ & $+0.987$ & 97.3\\
50 & 10 & 9 & 3 & $+0.0466$ & $+0.0438$ & $+1.064$ & $+1.063$ & 51.0\\
\midrule
50 & 5 & 4 & 1 & $+0.0635$ & $+0.0646$ & $+0.981$ & $+0.983$ & 96.6\\
50 & 5 & 6 & 2 & $+0.0592$ & $+0.0592$ & $+1.000$ & $+1.000$ & 88.5\\
50 & 5 & 9 & 3 & $+0.0282$ & $+0.0259$ & $+1.090$ & $+1.089$ & 38.7\\
\midrule
100 & 10 & 4 & 1 & $+0.0753$ & $+0.0769$ & $+0.979$ & $+0.979$ & 88.3$^\dagger$\\
100 & 10 & 6 & 2 & $+0.0836$ & $+0.0850$ & $+0.980$ & $+0.986$ & 97.6$^\dagger$\\
100 & 10 & 9 & 3 & $+0.0484$ & $+0.0456$ & $+1.061$ & $+1.059$ & 52.4$^\dagger$\\
\midrule
100 & 5 & 4 & 1 & $+0.0640$ & $+0.0651$ & $+0.981$ & $+0.983$ & 96.4$^\dagger$\\
100 & 5 & 6 & 2 & $+0.0602$ & $+0.0603$ & $+0.999$ & $+0.999$ & 89.2$^\dagger$\\
100 & 5 & 9 & 3 & $+0.0293$ & $+0.0270$ & $+1.083$ & $+1.082$ & 40.0$^\dagger$\\
\bottomrule\end{tabular}\end{table}
At 50\,Hz, 9 of 9 probe--step pairs cleared the 10\% two-phase control cutoff. Across those pairs 18 of 18 phase ratios were positive. The largest component frequency was 12\,Hz. At 100\,Hz the carrier and sinusoidal gain were both resampled at every physical display frame. Their strength percentages use only the sampled in-band maximum. The 100-Hz percentages describe that sampled band only.
\begin{table}[tbp]\centering\small
\caption{Fast-carrier P3 diagnostics. Signed means and ratios follow Table~\ref{tab:clock-inband}. At native 100\,Hz the carrier advances every frame and each gain value still lasts 20\,ms. Replay supplies the identical luminance of each original 50-Hz frame twice. The replay tests the input clock independently of changes in sampled motion. Its dash indicates that no tuning sweep was repeated with duplicated frames. A dagger denotes the restricted 100-Hz reference in Table~\ref{tab:clock-inband}.}\label{tab:clock-fast}
\setlength{\tabcolsep}{4pt}\begin{tabular}{@{}lrrrrrr@{}}\toprule
Display (Hz) & Step (ms) & $D_g$ & $D_\mu$ & \multicolumn{2}{c}{Phase ratios} & Control\\
& & & & 0.137 & 0.419 & (\%)\\\midrule
Native 50 & 20 & $-0.0004$ & $+0.0105$ & $-0.042$ & $-0.042$ & 6.1\\
Native 50 & 10 & $-0.0154$ & $+0.0053$ & $-2.877$ & $-2.877$ & 6.2\\
Native 50 & 5 & $-0.0185$ & $+0.0033$ & $-5.623$ & $-5.621$ & 4.9\\
Native 100 & 10 & $-0.0101$ & $+0.0061$ & $-1.669$ & $-1.668$ & 7.0$^\dagger$\\
Native 100 & 5 & $-0.0145$ & $+0.0038$ & $-3.854$ & $-3.853$ & 5.6$^\dagger$\\
Replay 100 & 10 & $-0.0154$ & $+0.0053$ & $-2.877$ & $-2.877$ & ---\\
Replay 100 & 5 & $-0.0185$ & $+0.0033$ & $-5.623$ & $-5.621$ & ---\\
\bottomrule\end{tabular}\end{table}
The 15.20-Hz diagnostic carrier in Table~\ref{tab:clock-fast} exceeds the 12-Hz primary limit. At the 50-Hz display the tuning peaks for 20, 10 and 5\,ms, respectively, were 0.1710 at 7\,Hz, 0.0858 at 5.5\,Hz, 0.0669 at 4.5\,Hz. The matched fast control fell below the cutoff at 3 of 3 native 50-Hz steps and 2 of 2 native 100-Hz steps. A larger full-band 100-Hz peak could only decrease these percentages. Both phase ratios were negative for P8 (0,4) and P3 at 20\,ms, P8 (0,3) and P3 at 10\,ms, and P8 (0,3) and P3 at 5\,ms. The pair after P8 gives its high-frame indices.
For the replay sham, the largest absolute change against native 50\,Hz was \(7.6\times 10^{-11}\) activity units over both phases, both matched steps and both constant and P3 conditions. Updating the drifting grating on every native 100-Hz frame changed P3 phase responses by up to 0.0053 units at the same integration step.
At the trained update the signed constant response was negative at every half-hertz grid point from 18.5 to 24.5\,Hz.
The 2.5-ms refinement sampled the three smooth gains and the fast P3 condition at a 50-Hz display. For the smooth gains the absolute differences in raw phase-mean $D$ from this reference, ordered as (5\,ms, 10\,ms), were 4\,Hz (0.00489, 0.01610), 6\,Hz (0.00862, 0.03168), 9\,Hz (0.00551, 0.02384). At 2.5\,ms, both phases preserved the control sign in 3 of 3 smooth probes. Fast P3 had $D=-0.01915$, phase ratios $-7.342$ and $-7.342$, and corresponding absolute differences (0.00063, 0.00379). Across these four conditions the 5-ms responses lay closer to the 2.5-ms measurements than the 10-ms responses.

\subsection{Predicting the sign from constant-contrast tuning}\label{sec:sweep-figure}
\begin{figure}[tbp]
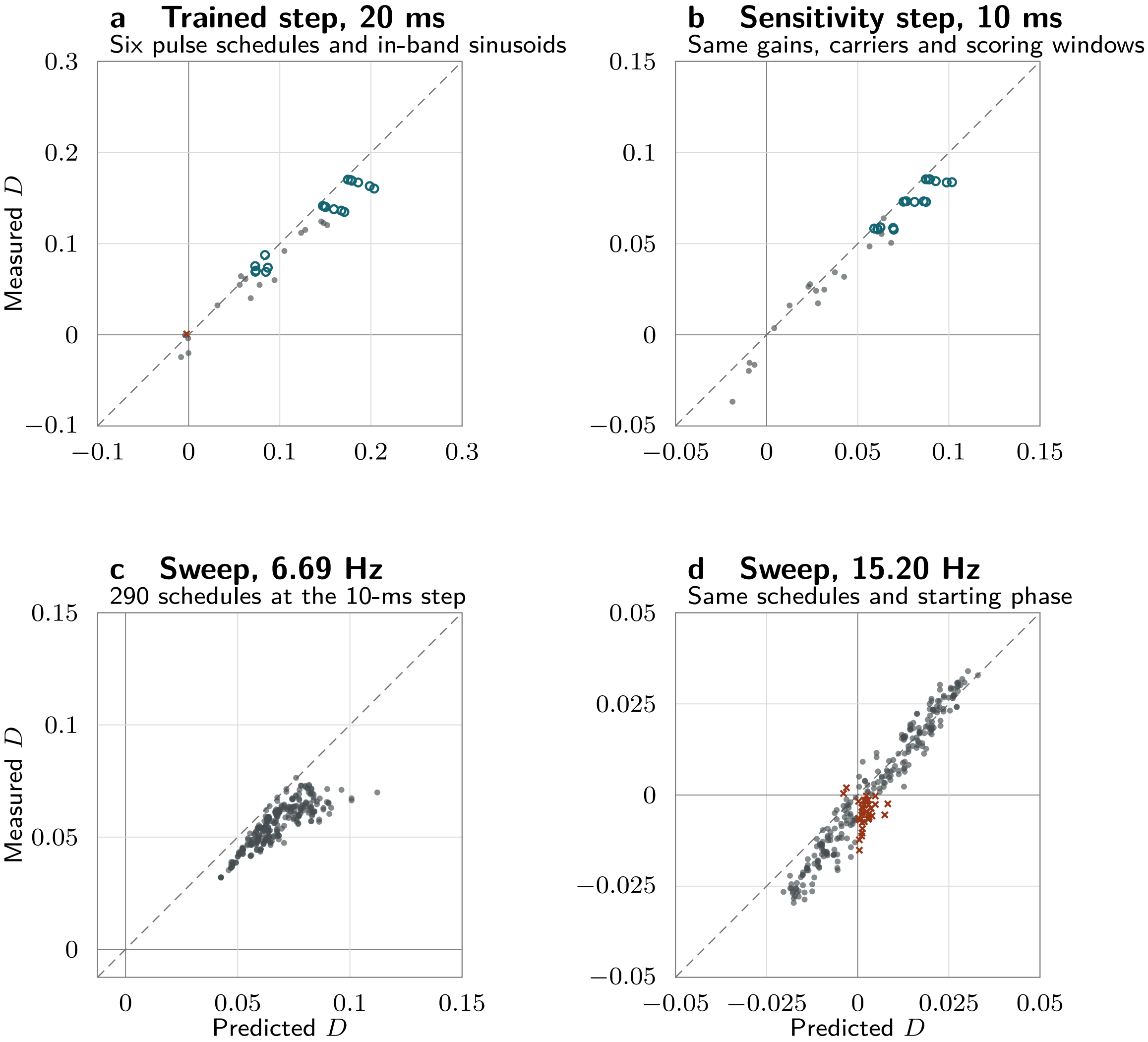
\centering
\resizebox{.94\linewidth}{!}{
}
\caption{Parameter-free prediction against full-network response for checkpoint 000. Both axes show raw membrane-activity units. The dashed diagonal marks equality. Thin lines intersect at zero. Gray points denote pulse schedules, open circles denote in-band sinusoids and crosses denote a sign disagreement at any plotted phase. Panels (a,b) use the two-phase mean. Panels (c,d) use the common first phase and have separate axis limits. Overlapping points can represent distinct schedules.}\label{fig:sweep-scatter}\end{figure}

For each integration step we estimated the signed tuning $T$ from the constant-gain phase means, set its DC and Nyquist values to zero, and extended the linear interpolant by oddness and display-periodicity. For a gain sampled over $P$ frames we used the normalized power in each discrete Fourier component,
\[ \widehat D(f,g)=\sum_{j=0}^{P-1}\left|\frac{\widehat g_j}{\mu}\right|^2 T(f+50j/P),\qquad \widehat g_j=P^{-1}\sum_{n=0}^{P-1}g_n e^{-2\pi i jn/P}.\]
This adds the predicted responses to independent sidebands. It has no fitted amplitude or sign threshold. We evaluated the six original pulse schedules at three carriers. For the primary band we crossed three carriers, three smooth gain frequencies and two modulation depths at each of two integration steps. The additional 10-ms screen compared 266 representatives of the rotation classes of fixed-mean gain-polytope vertices at periods 2--12 and 16, and 24 additional schedules ranked by the spectral prediction. The 290 nominal entries represent 284 periodic sequences up to cyclic rotation and repetition. Each entry was tested on two carriers at the same starting phase (0.137 turns). Another phase was measured for 36 schedules. We use the common phase for all sweep correlations and sign counts. Figure~\ref{fig:sweep-scatter} compares predicted and measured responses. Table~\ref{tab:sweep-prediction} separates sign errors by carrier and reports correlations before and after normalization.
The number of pulse conditions with correct signs at both phases varied by step, 20\,ms (17/18), 10\,ms (18/18). The frequency gate excluded 18/18 pulse conditions at 20~ms and 18/18 at 10~ms, including 6 and 6 weak controls, respectively. For the in-band sinusoidal probes, 18/18 at 20\,ms and 18/18 at 10\,ms passed both gates. The predictor matched both phases in 18 and 18 cases, respectively, with 0 and 0 measured two-phase reversals. Of the 580 sweep measurements, 580 included a carrier or sideband above the primary limit and 290 had a weak control. The counts overlap.
Across the in-band probes, pooling the raw activity values at 20 and 10\,ms separately gave correlations $0.965$ and $0.917$. After carrier normalization these fell to $0.191$ and $-0.228$. Agreement on positive signs therefore did not imply accurate prediction of the small relative amplitude changes among these gains.
For the 18 sinusoidal conditions per step we also predicted an unchanged response, $D_g=D_\mu$, using the same-duration, same-phase control. Mean absolute error divided by the tuning peak was 0.08970 for the spectral rule versus 0.02772 for the unchanged response at 20\,ms, and 0.08326 versus 0.00620 at 10\,ms. The spectral rule was closer in 2/18 and 0/18 conditions, respectively.
\begin{table}[tbp]\centering\small
\caption{Sign confusion and Pearson correlations for checkpoint 000. Within each sign pair the predicted sign comes first. Correlations use raw $D$ or ratios to the matched carrier control (norm.). The panel rows score phase means and the sweep scores its common first phase. The strength and frequency gates both apply to the eligible count.}\label{tab:sweep-prediction}
\setlength{\tabcolsep}{3.4pt}\begin{tabular}{@{}llrrrrrrrr@{}}\toprule
Design & Step & Carrier & \multicolumn{4}{c}{Sign counts} & $r$ raw & $r$ norm. & Eligible\\
& (ms) & (Hz) & $++$ & $+-$ & $-+$ & $--$ & & &\\\midrule
Pulse & 20 & 6.69 & 6 & 0 & 0 & 0 & $0.933$ & $0.933$ & 0/6\\
Pulse & 20 & 12.00 & 4 & 0 & 0 & 2 & $0.955$ & $0.955$ & 0/6\\
Pulse & 20 & 15.20 & 3 & 0 & 1 & 2 & $0.980$ & $0.980$ & 0/6\\
Pulse & 20 & Pooled & 13 & 0 & 1 & 4 & $0.977$ & $0.980$ & 0/18\\
\addlinespace[2pt]
Sinusoid & 20 & 3.00 & 6 & 0 & 0 & 0 & $0.315$ & $0.315$ & 6/6\\
Sinusoid & 20 & 5.00 & 6 & 0 & 0 & 0 & $-0.995$ & $-0.995$ & 6/6\\
Sinusoid & 20 & 7.00 & 6 & 0 & 0 & 0 & $-0.995$ & $-0.995$ & 6/6\\
Sinusoid & 20 & Pooled & 18 & 0 & 0 & 0 & $0.965$ & $0.191$ & 18/18\\
\addlinespace[2pt]
Pulse & 10 & 6.69 & 6 & 0 & 0 & 0 & $0.847$ & $0.847$ & 0/6\\
Pulse & 10 & 12.00 & 4 & 0 & 0 & 2 & $0.982$ & $0.982$ & 0/6\\
Pulse & 10 & 15.20 & 4 & 0 & 0 & 2 & $0.982$ & $0.982$ & 0/6\\
Pulse & 10 & Pooled & 14 & 0 & 0 & 4 & $0.974$ & $0.979$ & 0/18\\
\addlinespace[2pt]
Sinusoid & 10 & 3.00 & 6 & 0 & 0 & 0 & $-0.048$ & $-0.048$ & 6/6\\
Sinusoid & 10 & 5.00 & 6 & 0 & 0 & 0 & $-0.948$ & $-0.948$ & 6/6\\
Sinusoid & 10 & 7.00 & 6 & 0 & 0 & 0 & $-0.338$ & $-0.338$ & 6/6\\
Sinusoid & 10 & Pooled & 18 & 0 & 0 & 0 & $0.917$ & $-0.228$ & 18/18\\
\addlinespace[2pt]
Sweep & 10 & 6.69 & 290 & 0 & 0 & 0 & $0.852$ & $0.852$ & 0/290\\
Sweep & 10 & 15.20 & 143 & 35 & 2 & 110 & $0.973$ & $0.973$ & 0/290\\
\addlinespace[2pt]
\bottomrule\end{tabular}\end{table}
\paragraph{Prediction errors.} At 20\,ms the deposited gain \texttt{delay\_B8} on the 15.20-Hz carrier gave predicted $D=-0.0022$ and measured $D=+0.0010$. At 15.20\,Hz, \texttt{P07\_006} had predicted $D=+0.0004$ and measured $D=-0.0151$. At 15.20\,Hz, \texttt{P06\_003} had predicted $D=-0.0031$ and measured $D=+0.0020$. The median absolute predicted response at this carrier was 0.0018 among the 37 disagreements and 0.0127 among the 253 agreements.
At 6.69\,Hz, 0/36 had two negative responses and 0/36 changed sign between phases. At 15.20\,Hz, 13/36 had two negative responses and 0/36 changed sign between phases. Across the two-phase pulse and sinusoidal panels, 0 cases had a matching phase-mean sign but disagreement at an individual phase. The sweep counts describe the chosen waveform set in a single checkpoint.

\paragraph{Decomposing the response.}
We varied grating contrast, tested component addition and changed the luminance of the intervals between displaced gratings. These experiments all use checkpoint 000. Positive and negative signs refer to the same mirror-odd T4/T5 readout as above. For a single subtype we also retain the difference between mirror presentations before combining cell types. This distinguishes an offset shared by both directions from a contribution to the directional signal. The units are model membrane activity.
\subsection{How contrast scales the directional response}\label{sec:contrast-probe}
\begin{figure}[tbp]
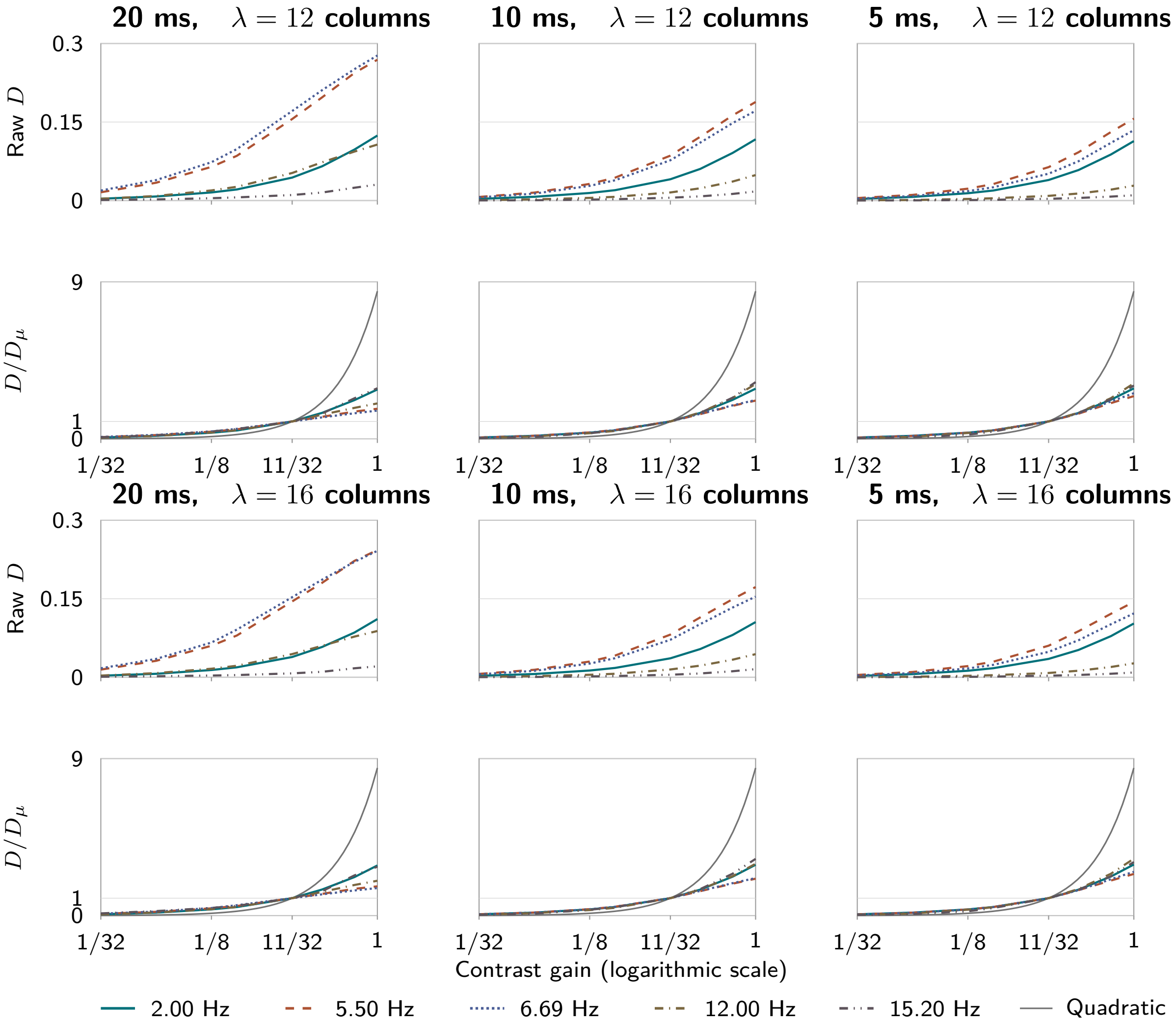
\centering
\resizebox{.97\linewidth}{!}{
}
\caption{Constant-grating contrast series for checkpoint 000. Each pair of rows shows raw signed activity followed by the mean of the two phase-specific ratios to the matched gain $11/32$. Lines connect eight sampled gains. The gray reference in the ratio panels gives $(g/\mu)^2$. Wavelength is in projected column steps, and the display rate is 50 Hz throughout.}\label{fig:contrast-probe}\end{figure}

We varied constant grating contrast at five carrier frequencies and eight gains. Figure~\ref{fig:contrast-probe} compares the measured gain dependence with quadratic scaling. Table~\ref{tab:contrast-exponents} gives the fitted exponents for both gain ranges. Luminance amplitude was $0.37g$ around mid-gray. Following 136 adaptation frames, we scored the nearest integer number of display frames to the first whole number of carrier cycles covering at least 272 frames. Each pair of mirrored directions at each of two phases gave signed $D$. We fit ordinary least squares to $\log|D|$ versus $\log g$ over gains $1/32$ to $11/32$ (five levels) and over the full range through 1 (eight levels). Each fit uses the phase-mean raw response. We omit a slope whenever the two phase series do not maintain one common nonzero sign over its fitting interval.
At 10\,ms and wavelength 12 the five low-gain exponents in order of increasing frequency were 1.06, 1.06, 1.06, 1.22, 1.33. At 5.5\,Hz the raw phase means were $+0.00682$, $+0.08580$ and $+0.18833$ for gains $1/32$, $11/32$ and 1, respectively. Raising gain from $11/32$ to 1 multiplied the physical amplitude by 2.91. Across these five carriers the raw response grew by factors 2.20--3.25, compared with 8.46 under a quadratic contrast law.
Across all 30 step--wavelength--frequency combinations, the matched gain-$11/32$ control was below 10\% of its positive tuning peak in 6. Calibration sampled the display band separately at each step and wavelength. Phase sign checks excluded 0 combinations from at least one population slope. The 24 strong, in-band settings had valid low-gain slopes from 0.92 to 1.30 and full-range slopes from 0.77 to 1.21.
\begin{table}[tbp]\centering\small
\caption{Population contrast exponents. Each entry gives the slopes for the low and full gain intervals. A dagger marks a control below 10\% of the matching tuning peak. The fastest carrier exceeds the primary frequency limit. A dash denotes inconsistent signs across gains or phases.}\label{tab:contrast-exponents}
\setlength{\tabcolsep}{3.6pt}\begin{tabular}{@{}rrccccc@{}}\toprule
Step (ms) & Wavelength & 2.00 Hz & 5.50 Hz & 6.69 Hz & 12.00 Hz & 15.20 Hz\\\midrule
20 & 12 & 1.05 / 1.03 & 0.95 / 0.82 & 0.92 / 0.78 & 1.14 / 1.00 & 1.00 / 0.98$^\dagger$\\
10 & 12 & 1.06 / 1.04 & 1.06 / 0.97 & 1.06 / 0.98 & 1.22 / 1.16 & 1.33 / 1.23$^\dagger$\\
5 & 12 & 1.06 / 1.04 & 1.08 / 1.02 & 1.10 / 1.04 & 1.29 / 1.20 & 1.33 / 1.26$^\dagger$\\
20 & 16 & 1.07 / 1.04 & 0.95 / 0.82 & 0.92 / 0.77 & 1.09 / 0.96 & 0.85 / 0.88$^\dagger$\\
10 & 16 & 1.08 / 1.05 & 1.06 / 0.96 & 1.06 / 0.97 & 1.22 / 1.15 & 1.33 / 1.23$^\dagger$\\
5 & 16 & 1.08 / 1.05 & 1.09 / 1.01 & 1.11 / 1.04 & 1.30 / 1.21 & 1.37 / 1.27$^\dagger$\\
\bottomrule\end{tabular}\end{table}
For each subtype we formed $(R_{\rm right}-R_{\rm left})/2$ before pooling types. At 10\,ms, wavelength 12 and 5.5\,Hz, the triples (signed response at gain $11/32$, low-gain slope, full-range slope) were T4b $(+0.07829, 0.99, 0.91)$, T5b $(-0.01649, 0.83, 0.80)$, T4a $(-0.03785, 1.01, 0.92)$, T5a $(-0.07196, 1.10, 1.01)$. Across 120 subtype curves, 2 had inconsistent signs for the full-range fit. The released four-subtype means retain both directions at each phase.

\paragraph{Do the spectral components add?}
At carrier frequency $f$ and modulation frequency $m$, the contrast waveform contains the carrier $C$ and two sidebands $U,L$ at $f\pm m$. Their contrast amplitudes are $0.37(11/32)$ for $C$ and $0.37(7/64)$ for each sideband. All three start with the same phase. We presented each tone, each pair and the triple, using the same two mirror pairs, and averaged over 250 frames (five seconds). Each constituent completes an integer number of cycles in the scored window. The six original frequency pairs are accompanied by a further pair whose lines all lie between 2 and 6 Hz.
\begin{table}[htbp]\centering\small
\caption{Component addition at $\lambda=12$, $\Delta t=10$ ms. The rule weights the independently measured, interpolated tuning curve by squared relative amplitude. The measured sum adds the three single-tone responses. The last column gives the residual $I=D_{CUL}-D_C-D_U-D_L$ divided by the in-band tuning maximum $T_{\max}$. Responses are means over both phases.}\label{tab:component-addition}
\begin{tabular}{rrrrrr}\toprule $f$ (Hz)&$m$ (Hz)&Rule&Measured sum&Measured $D_{CUL}$&$I/T_{\max}$\\\midrule
15.2 & 16.6 & $+0.0018$ & $-0.0057$ & $-0.0014$ & $+0.049$ \\
15.2 & 18.8 & $-0.0021$ & $-0.0168$ & $-0.0127$ & $+0.048$ \\
12.0 & 16.6 & $+0.0070$ & $-0.0111$ & $-0.0047$ & $+0.074$ \\
6.6 & 12.2 & $+0.0695$ & $+0.0508$ & $+0.0640$ & $+0.154$ \\
6.6 & 4.0 & $+0.0856$ & $+0.1002$ & $+0.0773$ & $-0.266$ \\
15.2 & 7.6 & $+0.0119$ & $+0.0252$ & $+0.0180$ & $-0.084$ \\
\midrule
4.0 & 2.0 & $+0.0889$ & $+0.1158$ & $+0.0746$ & $-0.481$ \\
\bottomrule\end{tabular}\end{table}
For the six original pairs, the twelve separate sideband responses at the reference setting range from 1.54 to 3.19 times their corresponding quadratic predictions. The upper-sideband ratios span 1.54--2.74, and lower-sideband ratios span 2.95--3.19. Replacing the interpolated tuning values with matched full-amplitude measurements on exactly the same signed tones and time windows gives 1.53 to 3.19. A locally linear amplitude dependence would give a ratio of 3.14.
Among the six original frequency pairs at 10 ms and wavelength 12, the largest absolute three-tone residual occurs at $f=6.6$ and $m=4.0$ Hz. The signed contributions of T4b, T5b, T4a and T5a to this residual are, respectively, $-0.0114, +0.0031, -0.0052, -0.0094$, summing to $-0.0229$ in membrane-activity units.
\begin{table}[htbp]\centering\small
\caption{Component tests across integration steps and spatial wavelengths. The sign tally compares the tuning rule with $D_{CUL}$ for the six original pairs. The middle column shows the largest absolute residual on those pairs relative to the maximum positive unmodulated readout sampled in $(0,12]$ Hz for that step and wavelength. The right-hand columns give the additional in-band case $(f,m)=(4,2)$ Hz.}\label{tab:component-extension}
\begin{tabular}{rrrrrr}\toprule $\lambda$ & $\Delta t$ (ms) & Correct signs & $\max |I|/T_{\max}$ & In-band rule & In-band $D_{CUL}$\\\midrule
12 & 5 & 5/6 & 0.273 & $+0.0746$ & $+0.0631$ \\
12 & 10 & 4/6 & 0.266 & $+0.0889$ & $+0.0746$ \\
12 & 20 & 6/6 & 0.303 & $+0.1290$ & $+0.1071$ \\
16 & 5 & 5/6 & 0.258 & $+0.0711$ & $+0.0605$ \\
16 & 10 & 4/6 & 0.243 & $+0.0851$ & $+0.0718$ \\
16 & 20 & 5/6 & 0.309 & $+0.1251$ & $+0.1029$ \\
\bottomrule\end{tabular}\end{table}
Across steps and wavelengths, the tuning rule consistently overestimated the additional in-band response, even though it predicted its sign correctly (Table~\ref{tab:component-extension}). The complete results include signed pair residuals, phase-specific responses and the contribution of each subtype for every setting. The residual for the complete stimulus includes all pair interactions and any interaction involving all three tones.

\subsection{Uniform luminance and apparent motion}\label{sec:brightness-probe}

For each deposited gain we compared contrast modulation $I=1/2+0.37g_n\cos\theta$ with whole-frame modulation $I=g_n(1/2+0.37\cos\theta)$. The moving harmonic is identical. The spatially uniform term changes from $1/2$ to $g_n/2$, whose time average is $11/64$. These trials change both the background level and its time course. Each gain has a constant control under the same convention and scoring duration.

At 10~ms and wavelength 12, both phase-specific signs agreed between the luminance conventions in 12 of 12 conditions. The ratio of absolute phase-averaged directional responses ranged from 0.146 to 0.947.

At 20~ms and wavelength 12, both phase-specific signs agreed between the luminance conventions in 9 of 12 conditions. The ratio of absolute phase-averaged directional responses ranged from 0.000987 to 2.6.

In a full strobe, a drifting grating appeared for one frame in every two, three or six. All intervening frames had uniform luminance 0, $1/2$ or 1. For apparent motion we held each grating position for two frames, inserted $K$ uniform frames, and advanced its spatial phase by a quarter cycle. The scoring window covered whole cycles of each periodic envelope or stepped pattern. Table~\ref{tab:quarter-brightness} gives the signed quarter-step responses. The released data include the two mirror presentations, two phases and four central subtype means for each condition.

\begin{table}[htbp]\centering\small
\caption{Raw signed quarter-step responses on checkpoint 000. Each entry is the phase mean of the opponent mirror difference $D$. Wavelength is in projected column steps. With no gap the backgrounds generate the same movie. The last three columns use four intervening frames (80~ms). Dashes mark unmeasured conditions.}\label{tab:quarter-brightness}
\begin{tabular}{rrrrrr}\toprule
Step (ms) & Wavelength & No gap & Dark & Gray & Light \\\midrule
20 & 12 & $+0.2554$ & $+0.0016$ & $-0.0595$ & $+0.0015$ \\
20 & 16 & $+0.2289$ & $+0.0016$ & $-0.0550$ & $+0.0011$ \\
10 & 12 & $+0.1725$ & $+0.0006$ & $-0.0188$ & $-0.0015$ \\
10 & 16 & $+0.1559$ & $-0.0007$ & $-0.0224$ & $-0.0020$ \\
5 & 12 & $+0.1371$ & $+0.0037$ & $-0.0007$ & $-0.0005$ \\
5 & 16 & $+0.1249$ & $+0.0017$ & $-0.0046$ & $-0.0015$ \\
2.5 & 12 & $+0.1216$ & $+0.0060$ & $+0.0056$ & $+0.0008$ \\
2.5 & 16 & $+0.1119$ & $+0.0036$ & $+0.0019$ & $-0.0006$ \\
1.25 & 12 & $+0.1142$ & --- & $+0.0081$ & --- \\
1.25 & 16 & $+0.1057$ & --- & $+0.0046$ & --- \\
\bottomrule\end{tabular}\end{table}

At 10~ms and wavelength 12, the gray-gap mirror differences before the opponent subtraction were $\mathrm{T4b}$ $-0.0132$, $\mathrm{T5b}$ $+0.0027$, $\mathrm{T4a}$ $+0.0060$, $\mathrm{T5a}$ $+0.0211$. These are directional activity differences averaged across the central cells of each subtype.
\paragraph{Effect relative to a quarter step with no gap.}
We divided the phase-averaged signed response with an 80-ms gap by its no-gap counterpart at the same wavelength and integration step. The accompanying phase counts retain small negative responses that would otherwise look similar to zero after rounding.
\begin{table}[htbp]\centering\small
\caption{Eighty-millisecond quarter-step gap. The entries give the raw signed readout as a percentage of the no-gap response. Parentheses give the number of phases with a negative mirror difference, out of two. Dashes mark unmeasured conditions.}\label{tab:quarter-brightness-fraction}
\begin{tabular}{rr rrr}\toprule
Step (ms) & Wavelength & Dark & Gray & Light \\\midrule
20 & 12 & $+0.6$ (0) & $-23.3$ (2) & $+0.6$ (0) \\
20 & 16 & $+0.7$ (0) & $-24.0$ (2) & $+0.5$ (0) \\
10 & 12 & $+0.4$ (0) & $-10.9$ (2) & $-0.9$ (2) \\
10 & 16 & $-0.5$ (2) & $-14.4$ (2) & $-1.3$ (2) \\
5 & 12 & $+2.7$ (0) & $-0.5$ (2) & $-0.4$ (2) \\
5 & 16 & $+1.4$ (0) & $-3.7$ (2) & $-1.2$ (2) \\
2.5 & 12 & $+5.0$ (0) & $+4.6$ (0) & $+0.7$ (0) \\
2.5 & 16 & $+3.2$ (0) & $+1.7$ (0) & $-0.5$ (2) \\
1.25 & 12 & --- & $+7.1$ (0) & --- \\
1.25 & 16 & --- & $+4.4$ (0) & --- \\
\bottomrule\end{tabular}\end{table}
The uniform frames change the response while preserving the moving spatial harmonic. This tests the predictor based on directional tuning and harmonic power. Spatial averaging over a finite region and sampling two phases can leave cross terms between the uniform and grating components in a more general second-order model.
At both phases and wavelengths the gray-gap response changed from negative at 5~ms to positive at 2.5~ms and remained positive at 1.25~ms. The two refinements used the same 50-Hz movies with 8 and 16 Euler updates per frame, respectively. Replaying the gray and no-gap movies with the public FlyVis simulator at both steps gave a maximum phase-specific discrepancy of $1.53\times 10^{-9}$ activity units.
Let $R_h$ be the gray-gap percentage in Table~\ref{tab:quarter-brightness-fraction} for step $h$ in milliseconds. As we halved the step from 10 to 1.25~ms, successive increases were 10.4, 5.1 and 2.5 percentage points at wavelength 12 and 10.7, 5.4 and 2.7 at wavelength 16. This approximate halving is consistent with first-order convergence. Linear extrapolation $2R_{1.25}-R_{2.5}$ suggests a positive small-step limit ($+9.6\%$ and $+7.0\%$, respectively). The finite sequence alone cannot establish the limiting sign.
For the out-of-band fast diagnostic at 10 ms and wavelength 12, 6 of 6 combinations of strobe periods two and three with a uniform gap gave negative responses at both phases. For period six, the corresponding phase-averaged mirror differences were $-0.0003$, $+0.0105$, $+0.0028$ for dark, gray and light frames, respectively.

\paragraph{Separating mean luminance from uniform flicker.}
Multiplying the whole frame by its gain changes both the spatial mean and the contrast. We independently varied the mean level $u$ and the zero-mean uniform term $q(g_n-\mu)/2$, with $q=0$ or $1$. The grating amplitude was $0.185g_n$ in every condition, allowing both mean levels and both flicker settings to remain within the display range. We used the P3 schedule and a duration-matched constant at both carriers. The spatial means are specified over one complete spatial cycle. Table~\ref{tab:uniform-factorial} gives the within-level flicker difference and the steady-level difference at fixed grating contrast.
\begin{table}[tbp]\centering\small
\caption{Mean-luminance and uniform-flicker effects at half the original grating amplitude, in raw phase-averaged $D$ units. The two middle columns give $D(q=1)-D(q=0)$ for each mean level. The last column gives $D(\mu/2)-D(1/2)$ at $q=0$.}\label{tab:uniform-factorial}
\begin{tabular}{@{}rrrrr@{}}\toprule
Step (ms) & Carrier (Hz) & Flicker at $u=\mu/2$ & Flicker at $u=1/2$ & Level effect\\\midrule
10 & 6.69 & $-0.00531$ & $-0.00849$ & $-0.01035$\\
10 & 15.20 & $+0.00479$ & $+0.00455$ & $-0.00107$\\
20 & 6.69 & $-0.04283$ & $-0.03925$ & $+0.00219$\\
20 & 15.20 & $+0.00219$ & $-0.00005$ & $-0.00230$\\
\bottomrule\end{tabular}\end{table}
At the configured 20-ms step and the 6.69-Hz carrier, adding uniform flicker about mean $1/2$ changed the mean readout from $+0.06426$ to $+0.02502$ while leaving the moving grating component identical. The observed difference therefore falls outside the parameter-free rule based only on the moving grating's frequency components. Uniform--carrier interactions in a finite spatial window are a possible explanation.

\subsection{Modeling and intervening on departures from spectral summation}
\paragraph{A joint accuracy criterion.}
We evaluated a descriptive tolerance on the fixed three-carrier and smooth within-band panels. The prediction must have the correct sign at each phase and each absolute error must be at most $0.10T_{\max}$ for that step and wavelength. This tolerance was chosen retrospectively for checkpoint 000. The spectral rule met both criteria more often than the unchanged control on the pulse panel and less often on the smooth panel at both steps (Table~\ref{tab:accuracy-both}).
\begin{table}[tbp]\centering\small
\caption{Sign and amplitude accuracy on the fixed panels (18 conditions per row). The last column applies the same joint criterion to the phase-matched constant as a prediction. Negative counts conditions with negative measurements at both phases.}\label{tab:accuracy-both}
\begin{tabular}{@{}lrrrrrr@{}}\toprule
Panel & Step (ms) & Negative & Sign & Amplitude & Joint & Constant joint\\\midrule
Smooth & 20 & 0 & 18 & 12 & 12 & 17\\
Pulse & 20 & 4 & 17 & 11 & 10 & 4\\
Smooth & 10 & 0 & 18 & 12 & 12 & 18\\
Pulse & 10 & 4 & 18 & 12 & 12 & 1\\
\bottomrule\end{tabular}\end{table}

\subsection{Testing a reduced description on held-out gains}\label{sec:heldout}
Let $a_j=|\widehat g_j|/\mu$, $V=\sum_{j\ne0}a_j^2$ and $Z=\sum_{j\ne0}a_j^{3/2}T(f_j)$, with the baseline $T_c=T(f)$. We compared the unchanged duration-matched control, the quadratic spectral rule, the same rule with exponent $3/2$, and a two-coefficient model
\[\widehat D=T_c+\beta Z+\gamma V T_c.\]
The last term allows modulation energy to change the carrier-dependent baseline. It vanishes for constant gain. Coefficients minimize squared raw prediction errors scaled by the tuning peak. Each primitive waveform at each carrier has equal weight in the fit. The quadratic and power formulas retain their independently measured tuning at the matching display, update and wavelength.
We used the 10-ms pulse sweep for training. Its 284 primitive waveforms were split into five folds by a deterministic hash, retaining both carriers and all nominal repetitions together. Each test prediction uses coefficients estimated exclusively from its training fold. We also held out each fundamental period in turn, each nominal period after excluding every shared primitive from training, and each waveform family (exhaustive or ranked). A carrier-transfer test trained on one carrier and evaluated the other only on disjoint waveforms. The complete-sweep fit ($\beta=0.730$, $\gamma=-0.120$) was frozen for all smooth and component tests.
\begin{table}[tbp]\centering\small
\caption{Held-out mean absolute error in units of the matched tuning peak. The first five rows pool the two sweep carriers. Smooth and component probes were evaluated with the frozen fit. Each component row includes every full carrier-plus-two-sideband stimulus at that clock and wavelength.}\label{tab:heldout-models}
\setlength{\tabcolsep}{4pt}\begin{tabular}{@{}lrrrrr@{}}\toprule
Test set & $n$ & Unchanged & Quadratic & Power 1.5 & Interaction\\\midrule
Primitive waveform & 580 & 0.212 & 0.096 & 0.071 & 0.056\\
Fundamental period & 580 & 0.212 & 0.096 & 0.071 & 0.059\\
Nominal period & 580 & 0.212 & 0.096 & 0.071 & 0.059\\
Waveform family & 580 & 0.212 & 0.096 & 0.071 & 0.142\\
Opposite carrier + new waveform & 580 & 0.212 & 0.096 & 0.071 & 0.231\\
Smooth, 20\,ms & 18 & 0.028 & 0.090 & 0.157 & 0.106\\
Smooth, 10\,ms & 18 & 0.006 & 0.083 & 0.158 & 0.103\\
Components, 20\,ms, $\lambda=16$ & 7 & 0.058 & 0.054 & 0.100 & 0.068\\
Components, 20\,ms, $\lambda=12$ & 7 & 0.063 & 0.049 & 0.086 & 0.054\\
Components, 10\,ms, $\lambda=16$ & 7 & 0.113 & 0.088 & 0.083 & 0.075\\
Components, 10\,ms, $\lambda=12$ & 7 & 0.124 & 0.100 & 0.084 & 0.082\\
Components, 5\,ms, $\lambda=16$ & 7 & 0.129 & 0.104 & 0.095 & 0.089\\
Components, 5\,ms, $\lambda=12$ & 7 & 0.136 & 0.112 & 0.101 & 0.096\\
\bottomrule\end{tabular}\end{table}
On the fast sweep carrier the fixed $3/2$ rule predicted 278/290 signs, with sensitivity 0.945 for negative responses and specificity 0.972 for positive responses. For the quadratic rule the corresponding fractions were 0.759 and 0.986. The unchanged control gave balanced accuracy 0.500 and the fitted interaction 0.945. The fixed power rule got 254/266 of the exhaustive fast signs and 24/24 of the independently ranked fast signs. All 290 measured slow responses were positive. Regressing the normalized measured response change on the predicted change (with intercept) gave slope 0.501 on the slow carrier and 0.937 on the fast. The slow-carrier slope corresponds to a roughly 2.00-fold overestimate of the scale of gain-dependent changes around the carrier response.
For the grouped waveform split (Table~\ref{tab:heldout-models}), the fitted-minus-quadratic difference in normalized mean absolute error was $-0.040$. A paired resampling interval was $[-0.044, -0.036]$, obtained from 1000 bootstrap draws of whole primitive waveforms, jointly across carriers and repeated nominal periods. This interval conditions on the finite waveform set, frozen predictions and checkpoint.
The 18 eligible smooth probes at the trained 20-ms update had 18 correct quadratic signs and 0 observed reversals. The quadratic rule was within 10\% of the tuning peak for 12/18, with a maximum error of 0.252 of peak. Corresponding raw MAE values were 0.01534 for the quadratic rule and 0.00474 for the unchanged control. At 10\,ms the 90th percentile of the quadratic error on the fast pulse sweep was 0.113 of peak. These are finite-design accuracy ranges.
On the slow sweep the largest quadratic error included A-P16\_001 (predicted $+0.1122$, measured $+0.0699$). For the 20-ms, wavelength-12 component tests the fitted model's largest raw discrepancy had predicted $+0.1326$ and measured $+0.1071$. When the fitted interaction was transferred to a new waveform family or to a new carrier together with new waveforms, its mean error was 0.142 or 0.231 of peak. Both exceeded the fixed quadratic error of 0.096 on the same use-once test rows. The fit describes amplitude changes within the two-carrier pulse collection but fails as a general replacement across carrier and stimulus families.

\subsection{Predicting a response at a second spatial wavelength}\label{sec:interaction-validation}

We asked whether measurements at one spatial wavelength predict the quarter-step response at another. We used wavelengths 12 and 16 in turn as the source and target, keeping the integration step and initial phase fixed. The only measurement supplied at the target wavelength was the corresponding no-gap response. These are retrospective splits of the deterministic checkpoint-000 measurements. The two directions of the split reuse the same wavelengths.

For each subtype or opponent readout $Y$, let $D_0>0$ denote the opponent response without a gap. At the source wavelength we measured $(Y_{K,b}-Y_0)/D_0$ for gap length $K$ and uniform level $b$. To predict the target response we multiplied this change by the target $D_0$ and added its measured $Y_0$. Using the common opponent scale avoids division by small subtype responses. For the opponent readout the rule reduces to applying the source ratio $D_{K,b}/D_0$ to the target no-gap response. A brightness-invariant comparison averages the source changes across dark, gray and light frames. Two further comparisons use the target no-gap response unchanged or set the directional response to zero.

The wavelength split used all four positive gap lengths at the source. The joint split omitted the 80-ms gap at both wavelengths and used the two neighboring gap lengths, 40 and 160~ms, to interpolate linearly at 80~ms for each background. The error analysis compares each prediction to its held-out phase response in raw activity units and as a fraction of the target no-gap opponent response.

\begin{table}[htbp]\centering\small
\caption{Held-out quarter-step predictions. Mean absolute errors (MAE) average over phases and conditions. The last column counts conditions in which the predicted sign equals the observed sign at both phases. A zero prediction has no strict sign.}\label{tab:interaction-validation}
\begin{tabular}{llrrr}\toprule
Withheld & Predictor & Raw MAE & Normalized MAE & Sign matches \\\midrule
Wavelength & Brightness-specific & 0.0023 & 0.014 & 66/72 \\
Wavelength & Pooled brightness & 0.0089 & 0.044 & 54/72 \\
Wavelength & No change from no gap & 0.1496 & 0.807 & 45/72 \\
Wavelength & Zero directional signal & 0.0377 & 0.231 & 0/72 \\
Wavelength and 80-ms gap & Brightness-specific & 0.0256 & 0.169 & 7/18 \\
Wavelength and 80-ms gap & Pooled brightness & 0.0308 & 0.190 & 5/18 \\
Wavelength and 80-ms gap & No change from no gap & 0.1878 & 1.041 & 7/18 \\
Wavelength and 80-ms gap & Zero directional signal & 0.0100 & 0.049 & 0/18 \\
\bottomrule\end{tabular}\end{table}

The withheld gray 80-ms condition gave a negative response at both phases in 6 of the 6 clock--wavelength settings. Brightness-specific interpolation predicted both phases negative in 2 of them. Its predicted phase-mean relative responses spanned $-16.6\%$ to $+29.9\%$, against $-24.0\%$ to $-0.5\%$ measured. A direct measurement of the same interval at another wavelength and an estimate from neighboring gap lengths therefore provide different information.

At a previously measured gap length (Table~\ref{tab:interaction-validation}), keeping brightness separate reduced mean absolute error from 0.044 to 0.014 in no-gap response units. For an unseen 80-ms interval the zero-response comparison had a lower normalized error (0.049) than interpolation (0.169). The zero comparison cannot predict a directional sign.

For the joint holdout, the raw subtype MAEs of brightness-specific interpolation were $\mathrm{T4b}$ 0.0288, $\mathrm{T5b}$ 0.0105, $\mathrm{T4a}$ 0.0130, $\mathrm{T5a}$ 0.0217. The phase predictions, both source--target directions and all comparison errors accompany the code. This calibrated description concerns the tested quarter-step stimulus family and leaves the contributing synapses unidentified.

\paragraph{Dependence on the presynaptic transfer function.}
We tested whether complete suppression of negative presynaptic activity is necessary for the three-tone interaction and the 80-ms gray-gap reversal. For each presynaptic cell $i$, let $a_i$ denote its activity after one second of uniform gray at the chosen step. The original transfer is $h(x)=\max(x,0)$. We replaced it throughout the network with $h(x)+0.1[\min(x,0)-\min(a_i,0)]$. This gives the negative branch a slope of 0.1 and preserves the original value at $a_i$. The graph, weights, time constants and stimulus movies were identical between runs.
The intact run checks the repeatability of the reference effect. The maximum absolute discrepancy between its subtype means and the original measurements was 0. For the modified network we separately checked that each 2-Hz calibration phase remained positive and reached 10\% of the intact tuning peak at the same step. Given that control, disappearance or sign reversal of the three-tone residual or of the gray-gap response would show sensitivity of the corresponding effect to this perturbation.
\begin{table}[htbp]\centering\small
\caption{Intact and leaky presynaptic responses at wavelength 12. $D_2$ is the 2-Hz calibration, $p$ the exponent over all eight gains at 5.5~Hz, and $I$ the response to a 4-Hz carrier with its two sidebands at 2 and 6~Hz minus their separately measured responses. $K=0$ denotes contiguous quarter-steps. The last columns give the responses with an 80-ms uniform gap. All $D$ and $I$ entries are in native membrane-activity units.}\label{tab:synapse-ablation}
\setlength{\tabcolsep}{2.5pt}\begin{tabular}{rlrrrrrrrr}\toprule ms&Transfer&Control&$D_2$&$p$&$I$&$K=0$&Dark&Gray&Light\\\midrule
10 & ReLU & pass & $+0.0406$ & 0.97 & $-0.0412$ & $+0.1725$ & $+0.0006$ & $-0.0188$ & $-0.0015$ \\
10 & Leaky & pass & $+0.0327$ & 0.99 & $-0.0343$ & $+0.1600$ & $-0.0018$ & $-0.0197$ & $-0.0028$ \\
20 & ReLU & pass & $+0.0438$ & 0.82 & $-0.0752$ & $+0.2554$ & $+0.0016$ & $-0.0595$ & $+0.0015$ \\
20 & Leaky & pass & $+0.0352$ & 0.86 & $-0.0630$ & $+0.2443$ & $-3.6\times 10^{-5}$ & $-0.0496$ & $+0.0009$ \\
\bottomrule\end{tabular}\end{table}
All 68 reported condition records were finite. The modified network retained its positive calibration at both model steps. The three-tone residual and gray-gap response remained negative with the leaky transfer (Table~\ref{tab:synapse-ablation}). These two signs survive a small negative-branch slope in this checkpoint. Because the transfer changed throughout the graph, the intervention tests sensitivity to that slope at the network level.
At 20~ms the signed T4b, T5b, T4a and T5a contributions to $I$ were $(-0.0360, +0.0083, -0.0171, -0.0305)$ in the intact network and $(-0.0260, +0.0038, -0.0185, -0.0224)$ with the leaky transfer.

\section{Discussion}
The horizontal T4/T5 population of checkpoint 000 retained the direction of motion in every eligible sinusoidal contrast condition. Constant-contrast gratings gave full-range contrast exponents of \FullSlopeLow{} to \FullSlopeHigh{} across \StrongSlopeCount{} well-driven, in-band combinations of carrier, wavelength and integration step. The readout was approximately proportional to contrast over much of this range. A quadratic detector would predict an exponent of two. Keeping the readout direction fixed therefore places little constraint on how accurately a detector predicts amplitude.

\paragraph{What the component experiment explains.}
A sinusoidally modulated grating supplies an exact stimulus-level comparison. Its input is the sum of a carrier and two sidebands, so the same network can be shown the complete movie and each of its three constituents separately. At a 4-Hz carrier, 2-Hz modulation and wavelength 12, the intact network responded less to the full movie than the sum of its three measured responses. At the configured 20-ms step the difference was \(\ComponentResidualPeak{}\) of the positive tuning peak. This comparison uses identical component frequencies, input amplitudes and observation windows. It exposes two distinct contributions to prediction error. One is the dependence of the response to a single tone on contrast. The other is the change in that response when other tones are present. On the eligible smooth panel at this step, the mean absolute error in units of the tuning peak was \SmoothBaselineError{} when carrying forward the matched unmodulated response and \SmoothSpectralError{} when summing the power-weighted components.

\paragraph{What the proof adds to the benchmark.}
For the two-delay detector the two gratings admit separate positive-contrast reversing waveforms. The larger of their two control-normalized scores has a strictly positive minimum over all periodic waveforms satisfying the gain bounds and mean. The same separation holds for a first-order filter throughout the certified retention interval. At retention \(0.95\) a single thirteen-frame waveform reverses both gratings. A successful joint waveform is direct evidence of joint reversal. Certifying its absence requires a bound valid for every period, including periods outside a numerical search. The certificates supply that bound for the stated correlation models. The FlyVis screen instead gives measurements for the waveforms actually presented to one released checkpoint.

\paragraph{Why the tuning controls matter.}
Referencing each response to the positive peak of the same tuning curve gives a common scale across carriers. In the diagnostic 15.20-Hz grating at 10~ms, the unmodulated signal was only \FastControlPercent{}\% of that peak. The alternating three- and five-frame gaps and the one-in-three pulse train gave signed responses of \(\FastEightPercent{}\%\) and \(\FastThreePercent{}\%\) of peak, respectively, with both phases negative. Their large ratios to the weak fast control in Table~\ref{tab:fly-score} thus describe a much smaller signal on the common activity scale. The gray-gap experiment supplies a separate timing test. It holds the quarter-cycle displacement fixed while changing the frames that intervene. With the same trained weights and display timing, the gray gap yields a negative response at the configured 20-ms update and a positive response at 2.5~ms at both wavelengths (Table~\ref{tab:quarter-brightness-fraction}). The sign is a property of the particular discrete model and stimulus.

\paragraph{Comparison with the fly experiment.}
Wu, Gou and Clark found that flies turned against the displacement of a sinusoidal grating after a mean-luminance interval \cite{wu}. With random binary patterns they reported significant reversed turning only at the largest displacement and the longer of two intervals (\(8/60\)~s). A dark interval abolished reversal in both turning and horizontal system (HS) neuron responses. A bright interval strengthened reversed turning relative to a gray interval, but HS responses showed no significant reversal.

Table~\ref{tab:fly-comparison} compares turning with the internal opponent signal of checkpoint 000. The flies saw a stationary sinusoidal grating for 200~ms before the interval. Our movies held each position for 40~ms. Both experiments yield a reversal for some gray intervals, but the model gives a weak positive response for the bright interval at 80~ms. Even for gray, reducing the update from 5 to 2.5~ms changes the sign at fixed display timing. Wu and colleagues also measured activity consistent with an afterimage upstream of T4/T5. The sign of our pooled response alone cannot distinguish an afterimage from a biphasic temporal response, whose negative lobe can itself leave a contrast-inverted trace \cite{strout}.

\begin{table}[htbp]\centering\small
\caption{Sinusoidal grating steps in flies and checkpoint 000. The first three rows compare fly turning at \(8/60\)~s \cite{wu} with model responses at 80~ms. Model entries are phase-mean \(D\) as a signed percentage of the no-gap value at wavelength 12 and a 20-ms update. Negative values indicate reversal.}\label{tab:fly-comparison}
\begin{tabular}{@{}>{\raggedright\arraybackslash}p{.19\linewidth}>{\raggedright\arraybackslash}p{.33\linewidth}>{\raggedright\arraybackslash}p{.40\linewidth}@{}}\toprule
Interval & Fly turning & FlyVis T4/T5 readout \\\midrule
Dark & Reversal abolished & \(+0.6\%\) \\
Gray & Reversed & \(-23.3\%\) \\
Bright & Stronger reversal than for gray & \(+0.6\%\) \\
\addlinespace Gray duration & Reversal at the longest tested interval (\(8/60\)~s) & 40~ms (\(-20.0\%\)), 80~ms (\(-23.3\%\)), 160~ms (\(+1.7\%\)) \\
\bottomrule\end{tabular}\end{table}

\paragraph{Scope of the measurements.}
The moving gratings span the horizontal retinal coordinate and the readout combines central T4a, T4b, T5a and T5b responses. It pools the light-increment and light-decrement pathways. The stored subtype means retain their separate contributions; the pooled signal alone cannot assign an effect to a particular synapse. Each initial two-speed trial used 136 display frames of adaptation followed by a finite scoring window. The response estimates therefore describe that stimulation history. All comparisons across model steps preserve the physical display time, so changing the number of Euler updates between frames can change the neural estimate while the movie itself is identical.

\section{Conclusion}
On the in-band smooth-motion benchmark, checkpoint 000 preserved the direction signal while departing from quadratic contrast scaling and from addition of individually measured component responses. In the gray-gap test at both wavelengths the response was negative at 20~ms, became positive at 2.5~ms and stayed positive at 1.25~ms. The direction signal therefore depends on the model update even when the physical stimulus is fixed. The mathematical benchmark answers the shared-waveform question exactly for the constructed detector and gratings. Changing gain separately at each speed can reverse both estimates even when every common waveform fails. The released stimuli, mirror-paired responses and certificates let an evaluator test three different claims on the same examples. These are a sign change at one speed, transfer of that sign change to a second speed, and prediction of its magnitude. The FlyVis results characterize an internal population readout in one trained network at specified integration steps.

\section*{Code, data, and provenance}
The source distribution contains the synthetic retinal movies, trained-checkpoint identifier and digest, cell-type responses, analytic witnesses and executable verifiers. The analytic companion (\texttt{benchmark/}) checks exact inequalities over the permitted gains. The model companion (\texttt{pilot/}) reconstructs the scores from the stored responses, and independently estimates drift from the saved retinal pixels. Both directories are in the ancillary files. The paper uses newly generated stimuli and publicly released parameters. The signed T4/T5 readout is an internal motion signal from one checkpoint. The experiment measures neither behavior nor the accuracy of a dense flow field.

An independent run through the official FlyVis simulator reproduced the archived tuning, contrast and gray-gap observations for checkpoint 000 at wavelength 12 across the 20-, 10- and 5-ms updates. The release includes the two-phase mirror measurements, their comparison tolerances and a script that rebuilds the comparison without weights. The separate ensemble protocol is archived with the code. Its other 49 networks have not been measured in this study.


\begin{thebibliography}{99}

\bibitem{horn} B.~K.~P. Horn and B.~G. Schunck.
Determining optical flow.
\emph{Artificial Intelligence}, 17, 185--203 (1981).
\href{https://doi.org/10.1016/0004-3702(81)90024-2}{doi:10.1016/0004-3702(81)90024-2}.

\bibitem{adelson} E.~H. Adelson and J.~R. Bergen.
Spatiotemporal energy models for the perception of motion.
\emph{Journal of the Optical Society of America A}, 2, 284--299 (1985).
\href{https://doi.org/10.1364/JOSAA.2.000284}{doi:10.1364/JOSAA.2.000284}.

\bibitem{fleet} D.~J. Fleet and A.~D. Jepson.
Computation of component image velocity from local phase information.
\emph{International Journal of Computer Vision}, 5, 77--104 (1990).
\href{https://doi.org/10.1007/BF00056772}{doi:10.1007/BF00056772}.

\bibitem{ranjan} A.~Ranjan, J.~Janai, A.~Geiger and M.~J. Black.
Attacking optical flow.
\emph{International Conference on Computer Vision}, 2404--2413 (2019).
\href{https://doi.org/10.1109/ICCV.2019.00249}{doi:10.1109/ICCV.2019.00249}.

\bibitem{schrodi} S.~Schrodi, T.~Saikia and T.~Brox.
Towards understanding adversarial robustness of optical flow networks.
\emph{IEEE/CVF Conference on Computer Vision and Pattern Recognition} (2022).
\href{https://doi.org/10.1109/CVPR52688.2022.00871}{doi:10.1109/CVPR52688.2022.00871}.

\bibitem{you} S.~You et al.
Physically real-time infrared attack against optical flow estimation networks.
\emph{arXiv}, preprint (2026).
\href{https://arxiv.org/abs/2607.26651}{arXiv:2607.26651}.

\bibitem{hr} B.~Hassenstein and W.~Reichardt.
Systemtheoretische Analyse der Zeit-, Reihenfolgen- und Vorzeichenauswertung bei der Bewegungsperzeption des R\"usselk\"afers \emph{Chlorophanus}.
\emph{Zeitschrift f\"ur Naturforschung B}, 11, 513--524 (1956).
\href{https://doi.org/10.1515/znb-1956-9-1004}{doi:10.1515/znb-1956-9-1004}.

\bibitem{vansanten} J.~P.~H. van Santen and G.~Sperling.
Temporal covariance model of human motion perception.
\emph{Journal of the Optical Society of America A}, 1, 451--473 (1984).
\href{https://doi.org/10.1364/JOSAA.1.000451}{doi:10.1364/JOSAA.1.000451}.

\bibitem{watson} A.~B. Watson, A.~J. Ahumada, Jr., and J.~E. Farrell.
Window of visibility: a psychophysical theory of fidelity in time-sampled visual motion displays.
\emph{Journal of the Optical Society of America A}, 3, 300--307 (1986).
\href{https://doi.org/10.1364/JOSAA.3.000300}{doi:10.1364/JOSAA.3.000300}.

\bibitem{poggio} T.~Poggio and W.~Reichardt.
Considerations on models of movement detection.
\emph{Kybernetik}, 13, 223--227 (1973).
\href{https://doi.org/10.1007/BF00274887}{doi:10.1007/BF00274887}.

\bibitem{tuthill} J.~C. Tuthill, M.~E. Chiappe and M.~B. Reiser.
Neural correlates of illusory motion perception in \emph{Drosophila}.
\emph{Proceedings of the National Academy of Sciences USA}, 108, 9685--9690 (2011).
\href{https://doi.org/10.1073/pnas.1100062108}{doi:10.1073/pnas.1100062108}.

\bibitem{shioiri} S.~Shioiri and P.~Cavanagh.
ISI produces reverse apparent motion.
\emph{Vision Research}, 30, 757--768 (1990).
\href{https://doi.org/10.1016/0042-6989(90)90101-P}{doi:10.1016/0042-6989(90)90101-P}.

\bibitem{strout} J.~J. Strout, A.~Pantle and S.~L. Mills.
An energy model of interframe interval effects in single-step apparent motion.
\emph{Vision Research}, 34, 3223--3240 (1994).
\href{https://doi.org/10.1016/0042-6989(94)90086-8}{doi:10.1016/0042-6989(94)90086-8}.

\bibitem{sheliga} B.~M. Sheliga, K.~J. Chen, E.~J. FitzGibbon and F.~A. Miles.
The initial ocular following responses elicited by apparent-motion stimuli: reversal by inter-stimulus intervals.
\emph{Vision Research}, 46, 979--992 (2006).
\href{https://doi.org/10.1016/j.visres.2005.09.001}{doi:10.1016/j.visres.2005.09.001}.

\bibitem{wu} H.~Wu, T.~Gou and D.~A. Clark.
Afterimages drive a shared visual motion-reversal illusion in \emph{Drosophila}.
\emph{bioRxiv}, preprint (2026).
\href{https://doi.org/10.64898/2026.01.19.700413}{doi:10.64898/2026.01.19.700413}.

\bibitem{flyvis} J.~K. Lappalainen et al.
Connectome-constrained networks predict neural activity across the fly visual system.
\emph{Nature}, 634, 1132--1140 (2024).
\href{https://doi.org/10.1038/s41586-024-07939-3}{doi:10.1038/s41586-024-07939-3}.

\bibitem{dhawan} A.~Dhawan.
FlyHack: Stress-testing mechanistic claims in a connectome-constrained visual model.
\emph{arXiv}, preprint (2026).
\href{https://arxiv.org/abs/2610.13018v1}{arXiv:2610.13018v1}.

\bibitem{garcia} A.~Garcia-Duran, A.~Rodriguez-Garcia, M.~Molano-Maz\'on, A.~Hyafil, S.~Ramaswamy and J.~K. Lappalainen.
Measuring robustness and efficiency in a connectome-constrained fly visual system model: Linking an adversarial and a perceptual illusion.
Accepted at \emph{NeurIPS 2026}.
\href{https://arxiv.org/abs/2611.14498v2}{arXiv:2611.14498v2}.

\bibitem{watanabe} E.~Watanabe.
Illusory-motion signals emerge in a connectome-constrained model of the fly visual system trained on optic flow.
\emph{arXiv}, preprint (2026).
\href{https://arxiv.org/abs/2612.02908v1}{arXiv:2612.02908v1}.

\end{thebibliography}
\end{document}